\pdfoutput=1
\documentclass[letterpaper]{article}
\usepackage[preprint]{aaai2027}
\usepackage[hyphens]{url}
\usepackage{graphicx}
\usepackage{natbib}
\usepackage{caption}
\usepackage{algorithm}
\usepackage{algorithmic}
\usepackage{amsmath}
\usepackage{amssymb}
\usepackage{multirow}
\usepackage{booktabs}
\usepackage{colortbl}

\title{Duet: Physics-Inspired Dual-Stream Recurrent Learning for Coupled Pressure--Velocity Fields}
\author{
Xigui Li\textsuperscript{\rm 1,2}\equalcontrib,
Yuchen Liu\textsuperscript{\rm 1}\equalcontrib,
Yinghao Zhang\textsuperscript{\rm 2,4},
Feiyang Xiao\textsuperscript{\rm 1},
Deshu Chen\textsuperscript{\rm 1,2},
Ruoxi Jiang\textsuperscript{\rm 1,2},\\
Chao Qu\textsuperscript{\rm 1,2},
Limei Han\textsuperscript{\rm 1,2},
Xin Guo\textsuperscript{\rm 2,1,5}\corresponding\thanks{Project leader.},
Yuan Qi\textsuperscript{\rm 1,2,6}\corresponding,
Yuan Cheng\textsuperscript{\rm 1,2,3,5}\corresponding
}
\affiliations{
\textsuperscript{\rm 1}Artificial Intelligence Innovation and Incubation Institute, Fudan University\\
\textsuperscript{\rm 2}Shanghai Academy of Artificial Intelligence for Science\\
\textsuperscript{\rm 3}Shanghai Key Lab of Intelligent Information Processing\\
\textsuperscript{\rm 4}Shanghai Innovation Institute\\
\textsuperscript{\rm 5}Synergy Labs\\
\textsuperscript{\rm 6}Zhongshan Hospital, Fudan University\\
lixigui@fudan.edu.cn, liuyuchen23@m.fudan.edu.cn, guoxin@sais.org.cn, \{qiyuan, cheng\_yuan\}@fudan.edu.cn
}

\begin{document}

\maketitle
\pagestyle{plain}

\begin{abstract}

Learning coupled pressure and velocity fields on large, variable-topology unstructured meshes remains challenging for data-driven computational fluid dynamics (CFD). Existing methods struggle to jointly support native cell-level prediction, nonlocal communication without dense cell-to-cell attention, and structured modeling of asymmetric pressure--velocity coupling. We introduce \textbf{Duet}, a physics-inspired dual-stream recurrent neural solver that, to our knowledge, is the first neural solver to combine native-cell recurrent propagation, non-exchangeable field-specific latent streams for pressure and velocity, and asymmetric cross-field exchange. Bidirectional Gated Delta scans along the three coordinate axes propagate information over native mesh cells in linear time. Multi-axis segment retrieval selects top-$k$ summaries from a global segment pool to complement the compressed recurrent state and support nonlocal communication. The streams communicate asymmetrically through gradient-shaped pressure-to-velocity transfer and content-based velocity-to-pressure feedback. Under a unified evaluation protocol on 1{,}000 vascular geometries from Aneumo, each evaluated under four inlet mass-flow conditions, Duet achieves lower pressure and joint-velocity errors than all nine baselines. Compared with LaMO, it reduces pressure and joint-velocity relative $\ell_2$ errors by 21.3\% and 22.7\%, respectively. Additional experiments on aircraft CFD extend the evaluation to external aerodynamics. These results highlight the value of jointly designing nonlocal mesh communication and physics-inspired asymmetric latent coupling for native-mesh CFD prediction.

\end{abstract}

\section{Introduction}

Learning reusable maps from geometry and boundary conditions to physical fields is a central goal of data-driven PDE solving \citep{lu2021deeponet,li2021fno,kovachki2021neuraloperator}. For computational fluid dynamics (CFD) on complex domains, a useful surrogate must often predict multiple interacting fields directly on the variable-topology mesh used by the numerical solver. In incompressible flow, pressure and velocity form a canonical coupled-field system: the governing equations couple them, yet they play distinct, non-exchangeable roles. Vascular CFD provides a demanding testbed because branching geometries require large unstructured meshes and repeated high-fidelity simulations across geometries and boundary conditions \citep{du2022hemodynamic,li2021aneurysmstent}.

Learning pressure and velocity directly on native CFD meshes remains difficult. First, unstructured meshes vary in size and topology, whereas many spectral operators are defined on regular grids and require geometric transformations or auxiliary latent grids to handle irregular domains \citep{li2021fno,li2023geofno,li2023gino}. Second, the prediction at one cell can depend on distant geometry and boundary conditions. Local message passing therefore requires many propagation steps, whereas dense attention is costly on meshes containing tens to hundreds of thousands of cells \citep{pfaff2020meshgraphnets,wu2024transolver}. Third, pressure and velocity are coupled but play asymmetric roles: classical projection and pressure-correction methods make their directional dependence explicit \citep{chorin1968projection,patankar1972simple}, whereas many general-purpose learned surrogates process them through a shared latent representation without explicitly modeling this relationship. The central challenge is therefore to combine native-cell prediction, long-range communication without dense cell-to-cell attention, and pressure--velocity-aware modeling within one architecture.

\begin{figure*}[t]
    \centering
    \includegraphics[width=\textwidth]{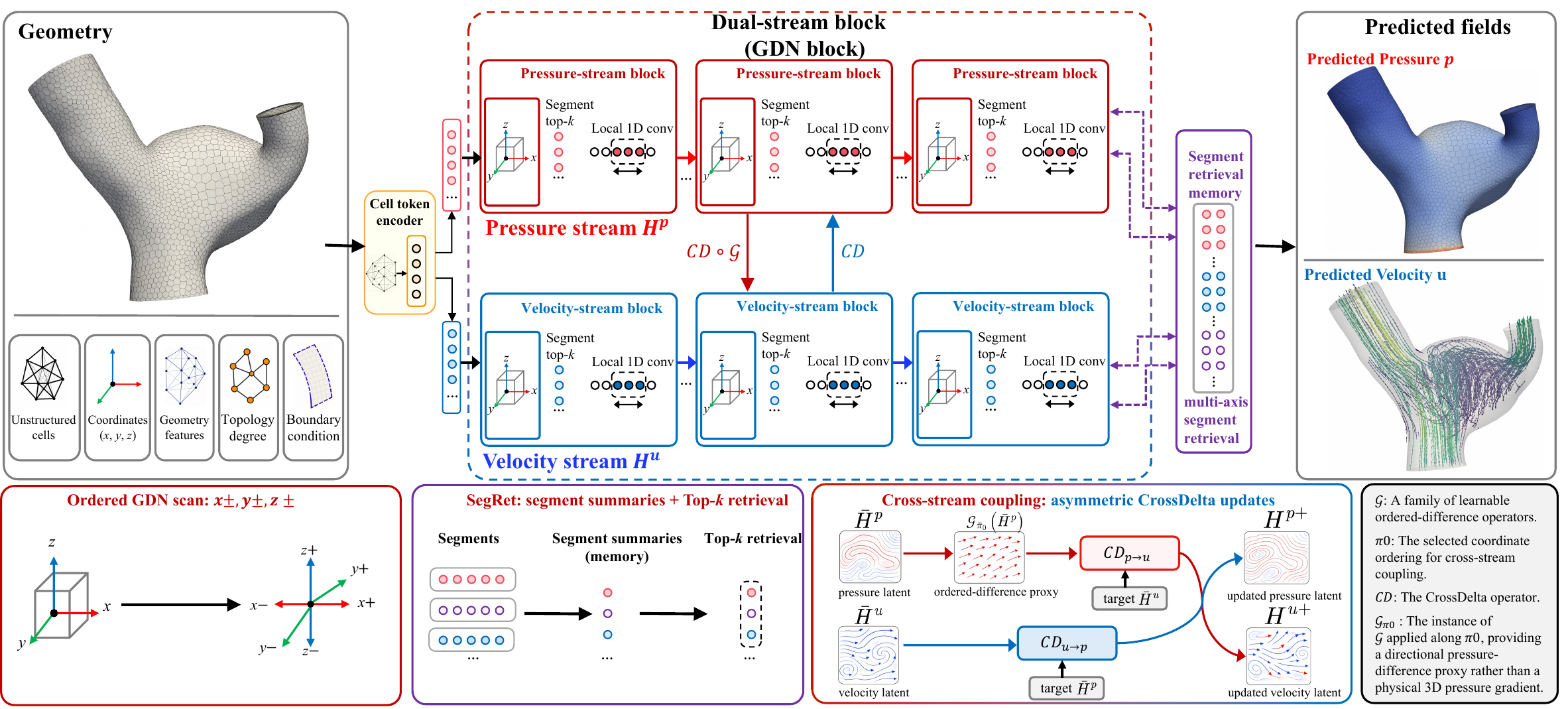}
    \caption{Overview of Duet. A shared cell-token encoder maps unstructured-mesh coordinates, geometric features, topology degree, and the inlet boundary condition to separate pressure (red) and velocity (blue) streams. Each stream combines bidirectional GDN scans along three axes, multi-axis top-$k$ segment retrieval (SegRet), and local 1D convolution. Three of six blocks are shown schematically; asymmetric CrossDelta ($\mathrm{CD}$) couples the streams after blocks 3 and 5. In the lower-right panel, both directions read the post-block latents $\bar{\mathbf H}^p,\bar{\mathbf H}^u$ and output updated states $H^{p+},H^{u+}$ ($\mathbf H^p_{\mathrm{new}},\mathbf H^u_{\mathrm{new}}$ in the text): pressure-to-velocity transfer applies the learned ordered-difference proxy $\mathcal{G}_{\pi_0}(\bar{\mathbf H}^p)$ along $\pi_0=x^+$ ($\mathrm{GradProxy}_{\pi_x}$), whereas velocity-to-pressure transfer uses $\bar{\mathbf H}^u$ directly. Separate heads predict cell-centered pressure and velocity.}
    \label{fig:overview}
\end{figure*}

Existing approaches address these requirements only in part. Point-based models pool pointwise features, while graph networks propagate messages along local edges \citep{qi2017pointnet,pfaff2020meshgraphnets}. Transformer solvers provide stronger nonlocal mixing \citep{hao2023gnot,alkin2024upt,wu2024transolver}, while recurrent neural operators offer an alternative mechanism for long-range PDE propagation \citep{ning2024mambano,tiwari2025lamo}. Across these families, most methods are not designed to preserve the distinct roles of pressure and velocity at the latent-architecture level. Physics-informed methods can couple the fields through residual losses \citep{raissi2020hfm,jin2021nsfnets}, but typically do not specify how their asymmetric relationship should be represented inside a supervised native-mesh solver. This leaves an underexplored architectural question: how can recurrent long-range propagation be integrated with pressure--velocity-specific latent streams and directional cross-field exchange on native unstructured mesh cells?

We introduce Duet, a physics-inspired dual-stream recurrent neural solver designed around this gap. Duet maintains separate pressure and velocity streams and propagates each through forward and reverse Gated Delta Network scans along the three coordinate axes \citep{yang2025gateddelta}. Multi-axis segment retrieval complements the compressed recurrent state by selecting top-$k$ summaries from a global pool of mesh segments. The streams communicate through asymmetric exchange pathways: gradient-shaped pressure-to-velocity transfer and content-based velocity-to-pressure feedback. These pathways encode a soft architectural inductive bias rather than imposing PDE-residual constraints. Figure~\ref{fig:overview} summarizes the resulting model.

On Aneumo's 1{,}000 vascular geometries and four inlet conditions~\citep{li2025aneumo}, Duet achieves the lowest pressure and joint-velocity errors among nine baselines, with reductions of 21.3\% and 22.7\% relative to LaMO. The accuracy advantage persists in comparisons at approximately 4.8M parameters, and ablations show the contributions of field separation, directional exchange, and retrieval. Double-Delta aircraft experiments extend the evaluation to external aerodynamics.

This work makes three contributions:

\begin{itemize}
    \item We formulate native-mesh pressure--velocity prediction as paired-field learning and introduce, to our knowledge, the first recurrent neural solver to combine native-cell propagation with non-exchangeable field streams and asymmetric cross-field exchange.

    \item We combine coordinate-ordered Gated Delta scans with multi-axis segment retrieval, enabling linear-time recurrent propagation and segment-level nonlocal communication on unstructured mesh cells.

    \item Experiments on vascular and aircraft CFD demonstrate improved pressure--velocity prediction, with ablations showing the contributions of recurrent communication, segment retrieval, and asymmetric cross-field exchange.
\end{itemize}

\section{Related Work}

\paragraph{Neural solvers on irregular geometries.}
Neural operators learn solution maps across problem instances, with DeepONet \citep{lu2021deeponet}, graph neural operators \citep{li2020gno}, and FNO \citep{li2021fno} providing representative formulations. Extensions to irregular domains either transform the geometry, as in Geo-FNO \citep{li2023geofno}, or exchange information with a latent grid, as in GINO \citep{li2023gino}. PointNet \citep{qi2017pointnet}, GraphSAGE \citep{hamilton2017graphsage}, and MeshGraphNets \citep{pfaff2020meshgraphnets} encode irregular samples through pointwise transformations, global pooling, or local graph propagation. Transformer solvers such as GNOT \citep{hao2023gnot}, UPT \citep{alkin2024upt}, and Transolver \citep{wu2024transolver} provide stronger nonlocal mixing through geometric gating, latent cross-attention, or physics-attention slices. Subsequent Transolver variants extend this design to million-cell and industrial-scale geometries \citep{luo2025transolverpp,wu2026transolver3}. Duet likewise predicts on native unstructured cells, but uses recurrent scans and segment retrieval rather than attention as its principal communication mechanism.

\paragraph{Recurrent models for PDEs and 3D data.}
Selective state-space and delta-rule models provide linear-time sequence processing with long-range recurrent states \citep{gu2024mamba,dao2024mamba2,yang2025gateddelta}. MambaNO and LaMO adapt recurrent propagation to PDE learning, while PointMamba and Pamba serialize 3D point sets for recognition tasks \citep{ning2024mambano,tiwari2025lamo,liang2024pointmamba,zhou2025pamba}. Duet uses Gated Delta recurrence as a communication substrate but addresses a different architectural question: it maintains field-specific recurrent states for pressure and velocity, propagates them through forward and reverse sweeps along three coordinate axes, and explicitly exchanges information between them.

\paragraph{Multi-field representation and physics-inspired coupling.}
HFM and NSFnets jointly infer pressure and velocity by enforcing Navier--Stokes residuals \citep{raissi2020hfm,jin2021nsfnets}, while SIMPLE-PINN incorporates a pressure-correction procedure into its training objective \citep{wei2026simplepinn}. CoDA-NO and PDE-Transformer instead tokenize physical variables to support learning across heterogeneous PDE systems \citep{rahman2024codano,holzschuh2025pdetransformer}. Duet is complementary to both strategies. It is trained as a supervised surrogate without PDE-residual losses, but encodes the distinct roles of pressure and velocity inside the architecture: a gradient-shaped pathway transfers information from pressure to velocity, whereas a content-based pathway provides feedback from velocity to pressure. Its contribution lies in combining this paired-field representation with recurrent long-range communication directly on native mesh cells.

\paragraph{Vascular CFD surrogates.}
Prior vascular surrogates predict patient-specific CFD quantities from vessel geometry or model flow-diverting interventions \citep{du2022hemodynamic,li2021aneurysmstent}, while AneuG-Flow and Aneumo provide datasets for intracranial aneurysm hemodynamics \citep{ding2025aneugflow,li2025aneumo}. Recent work also combines hierarchical PointNet++ processing with a Mamba state-space model for renal-artery hemodynamic prediction \citep{li2025renalmamba}. Duet instead predicts cell-centered pressure and velocity fields directly on native volumetric meshes and makes their directional coupling explicit in the latent architecture. We use Aneumo as the application testbed for this general paired-field learning problem.

\section{Method}

\subsection{Problem Formulation}
\label{sec:problem}

Let $\Omega \subset \mathbb{R}^3$ be a vascular domain discretized as an
unstructured volumetric cell mesh $\mathcal{M}$ with $N$ cells, where $N$
varies across geometries ($N \sim 10^4$--$10^5$).  Each cell $i$ is described
by: centered, per-case $z$-scored coordinates $\mathbf{x}_i \in \mathbb{R}^3$;
geometric attributes $\mathbf{g}_i = (v_i, d_i) \in \mathbb{R}^2$
(log-normalized volume and power-transformed boundary distance);
normalized mass-flow boundary condition $m \in [0,1]$; and
standardized log-degree $\delta_i \in \mathbb{R}$.  The steady-state
incompressible Navier--Stokes equations govern the flow field. Given the
geometry and inlet condition $m$, the goal is to learn
\begin{equation}
  \mathcal{G}_\theta:
  (\mathbf{x}_i,\mathbf{g}_i,m,\delta_i)_{i=1}^{N}
  \mapsto
  (\hat p_i,\hat{\mathbf{u}}_i)_{i=1}^{N},
  \label{eq:problem}
\end{equation}
where $\hat p_i\in\mathbb{R}$ is the final cell-centered pressure prediction
and $\hat{\mathbf{u}}_i=(\hat u_i,\hat v_i,\hat w_i)\in\mathbb{R}^3$ is the
final velocity prediction, both expressed in physical units. The main experiments use fixed training-set means and standard deviations for both training and output reconstruction.

\subsection{Architecture Overview}
\label{sec:overview}

\textbf{Duet} (Fig.~\ref{fig:overview}) is a \emph{dual-stream} neural solver that treats pressure and velocity as \emph{asymmetric but coupled} fields, propagated through separate recurrent streams with linear-time GDN scans. A single-stream block (SSB) consists of normalization/routing, CPE, scans/fusion, retrieval/local convolution, and residual/FFN updates. The full pipeline is summarized in Algorithm~\ref{alg:duet_forward}. The architecture predicts on native mesh cells. Its GDN scans are linear in the number of cells, while SegRet adds segment-level communication at lower cost than dense token-token attention.

\begin{algorithm}[t]
\caption{Overall forward pass of Duet}
\label{alg:duet_forward}
\textbf{Input}: Cell features $(\mathbf{X},\mathbf{G},m,\boldsymbol{\delta})$, scan orderings $\mathcal{R}$, and retrieval orderings $\Pi=\{\pi_x,\pi_y,\pi_z\}$\\
\textbf{Parameter}: Number of blocks $L$, coupling interval $K$, segment length $L_s$, retrieval depth $K_{\rm ret}$\\
\textbf{Output}: Cell-wise physical-field predictions $(\hat{\mathbf p},\hat{\mathbf u})$
\begin{algorithmic}[1]
\STATE $\mathbf{H} \leftarrow \mathrm{CellEncoder}(\mathbf{X},\mathbf{G},m,\boldsymbol{\delta})$
\STATE $\mathbf{H}^p \leftarrow W_p\mathbf{H}$; $\mathbf{H}^u \leftarrow W_u\mathbf{H}$
\FOR{$\ell=0,\ldots,L-1$}
  \STATE $\bar{\mathbf{H}}^p \leftarrow \mathrm{SSB}_p^{\ell}(\mathbf{H}^p;\mathcal{R},\Pi,L_s,K_{\rm ret})$
  \STATE $\bar{\mathbf{H}}^u \leftarrow \mathrm{SSB}_u^{\ell}(\mathbf{H}^u;\mathcal{R},\Pi,L_s,K_{\rm ret})$
  \IF{$\ell>0$ and $\ell \bmod K=0$}
    \STATE $\mathbf{Z}^p\leftarrow\mathrm{GradProxy}_{\pi_x}(\bar{\mathbf{H}}^p)$
    \STATE $\mathbf{H}_{\mathrm{new}}^u \leftarrow \mathrm{CrossDelta}_{p\to u}(\mathbf{Z}^p,\bar{\mathbf{H}}^u)$
    \STATE $\mathbf{H}_{\mathrm{new}}^p \leftarrow \mathrm{CrossDelta}_{u\to p}(\bar{\mathbf{H}}^u,\bar{\mathbf{H}}^p)$
    \STATE $(\mathbf{H}^p,\mathbf{H}^u) \leftarrow (\mathbf{H}_{\mathrm{new}}^p,\mathbf{H}_{\mathrm{new}}^u)$
  \ELSE
    \STATE $(\mathbf{H}^p,\mathbf{H}^u) \leftarrow (\bar{\mathbf{H}}^p,\bar{\mathbf{H}}^u)$
  \ENDIF
\ENDFOR
\STATE $\hat{\mathbf p} \leftarrow \mathrm{PressureOutput}(\mathbf{H}^p)$
\STATE $\hat{\mathbf u} \leftarrow \mathrm{VelocityOutputs}(\mathbf{H}^u)$
\STATE \textbf{return} $(\hat{\mathbf p},\hat{\mathbf u})$
\end{algorithmic}
\end{algorithm}

\subsection{Cell Token Encoder}
\label{sec:encoder}

The encoder maps heterogeneous per-cell features to a uniform $D$-dimensional
embedding via four independent linear sub-encoders, each followed by SiLU
activation:
\begin{equation}
  \mathbf{h}_i = \mathrm{LN}\!\left(
    W_o^{\rm enc} \left[
      \phi_x(\mathbf{x}_i) \;\|\;
      \phi_g(\mathbf{g}_i) \;\|\;
      \phi_m(m)            \;\|\;
      \phi_\delta(\delta_i)
    \right]
  \right),
  \label{eq:encoder}
\end{equation}
where each $\phi_\cdot$ is a Linear--SiLU layer projecting to $D/4$
dimensions, $\|$ denotes channel concatenation, $W_o^{\rm enc} \in \mathbb{R}^{D\times D}$
is a final linear projection, and $\mathrm{LN}$ is Layer Normalization.  The
shared token $\mathbf{h}_i$ is then split into pressure and velocity streams
via two independent linear projections:
$\mathbf{h}^p_i = W_p \mathbf{h}_i$,
$\mathbf{h}^u_i = W_u \mathbf{h}_i$.

Coordinates and geometric features are standardized within each case to represent relative geometry, and inlet mass flow is mapped to $[0,1]$; full preprocessing definitions are given in the supplementary material.

\subsection{Dual-Stream GDN Block with Multi-View Coordinate Ordering}
\label{sec:dual_block}

Each of the $L$ blocks takes $(\mathbf{H}^p, \mathbf{H}^u) \in
\mathbb{R}^{N \times D_p} \times \mathbb{R}^{N \times D_v}$ as input and
produces updated streams.  At the $\ell$-th block:
\begin{equation}
  \bar{\mathbf{H}}^{p,\ell} = \mathrm{SSB}_p\!\left(\mathbf{H}^{p,\ell}\right),
  \quad
  \bar{\mathbf{H}}^{u,\ell} = \mathrm{SSB}_u\!\left(\mathbf{H}^{u,\ell}\right),
  \label{eq:dual_forward}
\end{equation}
followed by the cross-field updates in
Eqs.~\eqref{eq:cross_p2u}--\eqref{eq:cross_u2p}
when $\ell>0$ and $\ell\bmod K=0$ (blocks 3 and 5 for $L{=}6$, $K{=}2$):
\begin{align}
\mathbf H_{\mathrm{new}}^{u,\ell}&=\mathrm{CrossDelta}_{p\to u}\!\left(\mathrm{GradProxy}_{\pi_x}(\bar{\mathbf H}^{p,\ell}),\bar{\mathbf H}^{u,\ell}\right),\label{eq:cross_p2u}\\
\mathbf H_{\mathrm{new}}^{p,\ell}&=\mathrm{CrossDelta}_{u\to p}\!\left(\bar{\mathbf H}^{u,\ell},\bar{\mathbf H}^{p,\ell}\right).\label{eq:cross_u2p}
\end{align}
The updated pair becomes $(\mathbf H^{p,\ell+1},\mathbf H^{u,\ell+1})$.

At non-coupling blocks,
$(\mathbf{H}^{p,\ell+1},\mathbf{H}^{u,\ell+1})
=(\bar{\mathbf{H}}^{p,\ell},\bar{\mathbf{H}}^{u,\ell})$. Thus both coupling
directions read the same post-SSB streams and are updated simultaneously.
The pressure and velocity streams use local convolution kernels of sizes
$k_{\rm loc}{=}7$ and $k_{\rm loc}{=}5$, respectively.

\paragraph{Gated Delta Network scan.}
For a sequence $\{\mathbf{h}_t\}_{t=1}^N$ sorted along ordering $\pi$, each
head of the Gated Delta Network \cite{yang2025gateddelta} maintains a
matrix-valued state $\mathbf{S}_t \in \mathbb{R}^{d_k \times d_v}$:
\begin{align}
\bar{\mathbf S}_t&=\lambda_t\mathbf S_{t-1},\qquad \mathbf e_t=\mathbf v_t-\bar{\mathbf S}_t^\top\mathbf k_t,\\
\mathbf S_t&=\bar{\mathbf S}_t+\eta_t\mathbf k_t\mathbf e_t^\top,\qquad \mathbf o_t=\mathbf S_t^\top\mathbf q_t,\label{eq:gdn}
\end{align}
where $\mathbf{q}_t,\mathbf{k}_t\in\mathbb{R}^{d_k}$,
$\mathbf{v}_t\in\mathbb{R}^{d_v}$, $\lambda_t\in(0,1]$ is the decay gate,
and $\eta_t\in[0,1]$ controls the delta correction.  A single GDN scan along ordering $\pi$ is:
\begin{equation}
  \mathcal{S}_\pi(\mathbf{H}) =
    \pi^{-1}\!\left(\mathrm{GDN}\!\left(\pi(\mathbf{H})\right)\right).
  \label{eq:scan}
\end{equation}

\paragraph{Multi-view propagation.}
Each block uses the six orderings $\mathcal R=\{x^+,x^-,y^+,y^-,z^+,z^-\}$, with a dedicated GDN layer for each. Let $\mathbf X=\mathrm{LN}(\mathbf H_{\mathrm{res}})$ and let $\pi_0$ be the first ordering. Sample-level routing, convolutional positional encoding (CPE), and view fusion are
\begin{align}
\mathbf a&=\mathrm{softmax}\!\left(\mathrm{MLP}\!\left(\tfrac1N\sum_i\mathbf X_i\right)\right),\label{eq:router}\\
\widetilde{\mathbf X}&=\mathbf X+\pi_0^{-1}\!\left(\mathrm{DWConv}_{k=3}(\pi_0(\mathbf X))\right),\label{eq:cpe}\\
\mathbf H^{\mathrm{global}}&=\sum_{r=1}^{6}a_r\mathcal S_{\pi_r}(\widetilde{\mathbf X}).\label{eq:view_agg}
\end{align}
The routing weights are shared by all cells in a sample, and all six scans are evaluated. Forward and reverse scans give complementary propagation directions, while the three axes expose different cell neighborhoods in the ordered sequences. CPE supplies short-range information before recurrent propagation. A separate depthwise local convolution with SiLU activation preserves a direct path for local features in the block residual.

\paragraph{Block residual.}
The GDN mixture is enhanced by SegRet, while the local branch applies a
depthwise convolution to the same CPE-enhanced features:
\begin{align}
  \mathbf{G} &= \mathrm{SegRet}\!\left(
    \widetilde{\mathbf{X}},\mathbf{H}^{\mathrm{global}};\Pi\right), \\
  \mathbf{L} &= \pi_0^{-1}\!\left(
    \mathrm{LocalConv}_{k_{\rm loc}}(\pi_0(\widetilde{\mathbf{X}}))\right), \\
  \mathbf{H}^\prime &= \mathbf{H}_{\mathrm{res}}
    + \mathrm{Dropout}\!\left(
        \mathbf{G} + \mathbf{L}
      \right), \\
  \mathbf{H}^{\mathrm{out}} &= \mathbf{H}^\prime
    + \mathrm{Dropout}\!\left(
        \mathrm{FFN}(\mathrm{LN}(\mathbf{H}^\prime))
      \right),
  \label{eq:block_residual}
\end{align}
where FFN is a two-layer MLP with hidden expansion $4\times$ and GELU
activation.

\subsection{Multi-Axis Segment Retrieval (SegRet)}
\label{sec:segret}

Recurrent GDN scans compress previous tokens into a fixed-size state.  We
augment each stream block
with \textbf{Multi-Axis Segment Retrieval (SegRet)}, a lightweight
retrieval memory over three complementary spatial axes ($x^+, y^+, z^+$).
For each axis $r$, let $\mathcal I_j^r$ contain the valid cells in segment $j$ of the ordered sequence. SegRet builds summaries from pre-GDN features and queries them using the post-GDN representation:
\begin{equation}
 \mathbf s_j^r=W_s^r\mathrm{LN}\!\left(\frac{1}{|\mathcal I_j^r|}
 \sum_{t\in\mathcal I_j^r}\mathbf h_t^{\mathrm{in},r}\right).
 \label{eq:segret_summary}
\end{equation}
Linear projections give queries $\mathbf q_i^r$ from $\mathbf h_i^{\mathrm{out},r}$ and keys/values $\mathbf k_j^r,\mathbf v_j^r$ from $\mathbf s_j^r$. Each cell selects the highest-scoring $\min(K_{\rm ret},S)$ summaries, indexed by $\mathcal J_i^r$, and retrieves
\begin{equation}
 \mathbf c_i^r=\sum_{j\in\mathcal J_i^r}
 \frac{\exp(\langle\mathbf q_i^r,\mathbf k_j^r\rangle/\sqrt D)}
 {\sum_{l\in\mathcal J_i^r}\exp(\langle\mathbf q_i^r,\mathbf k_l^r\rangle/\sqrt D)}\mathbf v_j^r.
 \label{eq:segret_context}
\end{equation}
A channel-wise gate from the post-GDN feature controls the projected context added to each cell. After restoring native cell order, sample-level weights combine the three axis-specific outputs. This separates the stored segment content from the recurrently informed query, giving each cell direct access to selected summaries beyond the compressed recurrent state. The full pseudocode is given in the supplementary material.

Computing token-to-segment scores costs $\mathcal{O}(NSD)$, where $S=\lceil N/L_s\rceil$ and $D$ is the stream width. For fixed segment length $L_s$, this gives $\mathcal{O}(N^2D/L_s)$ scoring complexity. Each cell selects its top-$K_{\rm ret}$ summaries from the global segment pool, using approximately $L_s$ fewer score comparisons than dense cell-to-cell attention.

\subsection{Physics-Inspired Cross-Field Coupling}
\label{sec:cross}

For steady incompressible Newtonian flow, momentum balance and continuity give
\begin{equation}
 \rho(\mathbf u\cdot\nabla)\mathbf u=-\nabla p+\mu\nabla^2\mathbf u,
 \qquad \nabla\cdot\mathbf u=0,
 \label{eq:ns_motivation}
\end{equation}
where $p$ is physical pressure, $\rho$ is density, and $\mu$ is dynamic viscosity. Pressure enters momentum balance through its gradient, while velocity enters through transport and the incompressibility constraint. Duet uses this directional structure as a soft architectural inductive bias in latent space. The two transfer directions share the CrossDelta functional form and use independent parameters: a pressure-latent difference proxy supplies $p\to\mathbf u$ transfer, while velocity-latent content supplies $\mathbf u\to p$ feedback.

\paragraph{CrossDelta operator.}
CrossDelta writes a source
stream $\mathbf{Z}\in\mathbb{R}^{N\times D_s}$ into a target stream
$\mathbf{Y}\in\mathbb{R}^{N\times D_t}$ through a token-wise,
key-conditioned delta correction.  For cell $i$ and head $h$:
\begin{align}
  \mathbf{k}_i &= W_k\tilde{\mathbf{z}}_i,\quad
  \mathbf{v}_i=W_v\tilde{\mathbf{z}}_i,\quad
  \mathbf{b}_i=\sigma(W_b\tilde{\mathbf{z}}_i), \label{eq:cd_proj}\\
  \hat{\mathbf{k}}_{i,h}
    &=\frac{\mathbf{k}_{i,h}}
      {\lVert\mathbf{k}_{i,h}\rVert_2+\varepsilon}, \\
  \mathbf{d}_{i,h}
    &=b_{i,h}\!\left[
      \mathbf{v}_{i,h}
      -\langle\mathbf{y}_{i,h},\hat{\mathbf{k}}_{i,h}\rangle
       \hat{\mathbf{k}}_{i,h}\right], \label{eq:cd_retrieve}\\
  \mathbf{y}_i^{\rm new}
    &=\mathbf{y}_i+
      \sigma(W_g\mathbf{y}_i)\odot
      \mathrm{Dropout}\!\left(
      W_o^{\rm cd}\operatorname{vec}
      ([\mathbf{d}_{i,h}]_{h=1}^{H_c})\right),
      \label{eq:cd_update}
\end{align}
where $\tilde{\mathbf{z}}_i = \mathrm{LN}(\mathbf{z}_i)$,
$\mathbf{y}_{i,h}$ is head $h$ of the reshaped target,
$\mathbf{b}_i\in(0,1)^{H_c}$ contains per-head strengths, and $W_g$
implements a channel-wise sigmoid gate on the target. Intuitively, the
source defines a key direction and a candidate value for each target head.
CrossDelta forms a source-conditioned correction by comparing this value
with the target projection onto the source-derived key, and injects the
resulting multi-head correction through a target-dependent gated residual.

\paragraph{Pressure-to-velocity: gradient-shaped coupling.}
The pressure gradient in the momentum equation motivates a learned difference filter for pressure-to-velocity transfer. Following the idea of learnable differential filters~\citep{long2018pdenet}, we transform the pressure latent along the fixed $x^+$ ordering $\pi_x$:
\begin{equation}
  \mathbf{Z}^p =
  W_{\rm grad}\,\mathrm{LN}\!\left[
    \pi_x^{-1}\!\left(
      \mathrm{DWConv}_{k=5}(\pi_x(\mathbf{H}^p))
    \right)\right],
  \label{eq:grad_proxy}
\end{equation}
where $W_{\rm grad}$ is a dense channel-mixing projection.  The resulting
$\mathbf{Z}^p$ serves as a directional pressure-latent difference proxy
for CrossDelta to update $\mathbf{H}^u$. The depthwise kernel starts from
the central-difference-inspired pattern
$[-\tfrac{1}{2},0,0,0,+\tfrac{1}{2}]$ and is learned jointly with the model.

\paragraph{Velocity-to-pressure: content-based feedback.}
The reverse direction transfers the velocity-stream representation to the
pressure stream through content-based feedback. CrossDelta takes
$\mathbf{Z}=\mathbf{H}^u$ and $\mathbf{Y}=\mathbf{H}^p$ in
Eqs.~\eqref{eq:cd_proj}--\eqref{eq:cd_update}. The velocity latent determines
the source keys and values, while pressure-dependent gates regulate the
correction to each cell.

\begin{table*}[t]
\centering
\setlength{\tabcolsep}{2.5pt}
\begin{tabular*}{\textwidth}{@{\extracolsep{\fill}}lc ccccc cc c c@{}}
\toprule
\multirow{2}{*}{\textbf{Model}}
 & \textbf{\#Params}
 & \multicolumn{5}{c}{\textbf{Relative $L_2$ Error $(\downarrow)$}}
 & \multicolumn{2}{c}{\textbf{MAE $(\downarrow)$}}
 & \textbf{P99 $(\downarrow)$}
 & \textbf{$R^2_p$ $(\uparrow)$} \\
\cmidrule(lr){3-7}\cmidrule(lr){8-9}
 & (M)
 & $p$ & $u$ & $v$ & $w$ & $\mathbf{u}$
 & $p$ (Pa) & $\mathbf{u}$ (m/s)
 & $p$ (Pa)
 &  \\
\midrule
\rowcolor[gray]{0.93}
\multicolumn{11}{@{}l}{\textbf{\textit{Point-based models}}} \\
PointNet & 0.23 & 0.4310 & 0.5051 & 0.5208 & 0.5009 & 0.4907 & 63.31 & 0.0524 & 207.68 & -0.1056 \\
\rowcolor[gray]{0.93}
\multicolumn{11}{@{}l}{\textbf{\textit{Graph-based models}}} \\
GraphSAGE & 0.37 & 0.2233 & 0.2709 & 0.2820 & 0.2655 & 0.2610 & 30.83 & 0.0281 & 111.68 & 0.6645 \\
MeshGraphNets & 2.33 & 0.2998 & 0.2682 & 0.2697 & 0.2637 & 0.2557 & 33.94 & 0.0234 & 173.11 & 0.3788 \\
\rowcolor[gray]{0.93}
\multicolumn{11}{@{}l}{\textbf{\textit{Transformer-based models}}} \\
UPT & 28.39 & 0.6034 & 0.6427 & 0.6420 & 0.6214 & 0.6118 & 104.30 & 0.0652 & 268.71 & -2.6806 \\
GNOT & 19.38 & 0.7891 & 0.6358 & 0.6455 & 0.6349 & 0.6317 & 159.97 & 0.0668 & 313.92 & -2.8311 \\
Transolver & 0.74 & 0.1180 & 0.2028 & 0.2063 & 0.2008 & 0.1963 & 19.25 & 0.0212 & 68.01 & 0.9198 \\
Transolver++ & 0.64 & 0.1465 & 0.2244 & 0.2311 & 0.2183 & 0.2163 & 20.10 & 0.0226 & 73.35 & 0.7122 \\
\rowcolor[gray]{0.93}
\multicolumn{11}{@{}l}{\textbf{\textit{Other neural models}}} \\
LaMO & 1.96 & 0.0930 & 0.1823 & 0.1870 & 0.1777 & 0.1753 & 15.28 & 0.0187 & 56.50 & 0.9459 \\
DoMINO & 13.90 & 0.2827 & 0.2161 & 0.2315 & 0.2126 & 0.2098 & 22.16 & 0.0185 & 101.49 & 0.0916 \\
\rowcolor[gray]{0.93}
\multicolumn{11}{@{}l}{\textbf{\textit{Duet and component ablations}}} \\
\textbf{Duet (full)} & 4.86 & \textbf{0.0732} & \textbf{0.1406} & \textbf{0.1450} & \textbf{0.1378} & \textbf{0.1356} & \textbf{13.51} & \textbf{0.0146} & \textbf{48.85} & \textbf{0.9695} \\
$-$ cross-coupling & 4.79 & 0.0961 & 0.1412 & 0.1452 & 0.1400 & 0.1365 & 16.15 & 0.0146 & 62.34 & 0.9498 \\
$-$ SegRet & 3.71 & 0.0859 & 0.1585 & 0.1636 & 0.1561 & 0.1532 & 15.37 & 0.0167 & 54.46 & 0.9587 \\
Direct exchange & 4.86 & 0.0846 & 0.1576 & 0.1638 & 0.1563 & 0.1531 & 14.91 & 0.0166 & 52.62 & 0.9598 \\
Shared GDN & 4.86 & 0.0811 & 0.1533 & 0.1572 & 0.1509 & 0.1479 & 14.55 & 0.0160 & 50.19 & 0.9639 \\
Only $p\to\mathbf u$ & 4.84 & 0.1117 & 0.1549 & 0.1592 & 0.1522 & 0.1496 & 18.75 & 0.0163 & 72.70 & 0.9361 \\
Only $\mathbf u\to p$ & 4.81 & 0.0847 & 0.1585 & 0.1637 & 0.1564 & 0.1536 & 15.34 & 0.0166 & 53.70 & 0.9603 \\
Global pooling & 4.86 & 0.0836 & 0.1606 & 0.1664 & 0.1597 & 0.1562 & 14.92 & 0.0169 & 54.21 & 0.9610 \\
\bottomrule
\end{tabular*}
\caption{Test performance on Aneumo using fixed training-set target statistics, averaged over 412 geometry--condition samples. Relative $\ell_2$ errors are reported for pressure, individual velocity components, and joint velocity. MAE and pressure P99 are measured in physical units. Ablation definitions and training settings are given in the text and supplementary material. Best results in each metric are in \textbf{bold}.}
\label{tab:main}
\end{table*}

\subsection{Prediction Heads and Loss}
\label{sec:heads_loss}

After $L$ dual-stream blocks, one MLP head is assigned to pressure from
$\mathbf{H}^p$, while $\mathbf{H}^u$ is split into three slices
$(\mathbf{H}^u_{(1)},\mathbf{H}^u_{(2)},\mathbf{H}^u_{(3)})$ of width
$D_v/3=32$ and decoded by independent component heads.  All heads use
LN--Linear--GELU--Linear; the component heads specialize the three velocity
outputs while retaining a shared velocity backbone:
\begin{equation}
o_{c,i}=\mathrm{MLP}_c(\mathbf F_i^c),\qquad c\in\{p,u,v,w\},\label{eq:heads}
\end{equation}
where $\mathbf F_i^p=\mathbf H_i^p$ and $(\mathbf F_i^u,\mathbf F_i^v,\mathbf F_i^w)=(\mathbf H^u_{(1),i},\mathbf H^u_{(2),i},\mathbf H^u_{(3),i})$.

\paragraph{Training objective.}
Let $\mathbf Y_s\in\mathbb R^{N_s\times4}$ collect the kinematic pressure and three velocity components of sample $s$. For each channel $c\in\{p,u,v,w\}$, we compute a mean $\mu_c^{\mathrm{tr}}$ and standard deviation $\sigma_c^{\mathrm{tr}}$ over the training cells and use them throughout training and inference:
\begin{align}
 z_{c,s,i}&=\frac{y_{c,s,i}-\mu_c^{\mathrm{tr}}}{\sigma_c^{\mathrm{tr}}},
 \label{eq:train_target_normalization}\\
 \hat y_{c,s,i}&=\mu_c^{\mathrm{tr}}+\sigma_c^{\mathrm{tr}}o_{c,s,i}.
 \label{eq:train_inverse_normalization}
\end{align}
Writing the four head outputs as $\mathbf O_s$ and the normalized targets as $\mathbf Z_s$, the mini-batch objective is
\begin{equation}
 \mathcal L(\theta)=\frac{1}{|\mathcal B|}\sum_{s\in\mathcal B}
 \frac{\|\mathbf O_s-\mathbf Z_s\|_F}{\|\mathbf Z_s\|_F+\varepsilon},
 \qquad \varepsilon=10^{-8}.
 \label{eq:training_loss}
\end{equation}
After inverse normalization, pressure is converted to Pa as $\hat p_{s,i}=\rho\hat y_{p,s,i}$, with $\rho=1050\,\mathrm{kg/m^3}$; velocity components are expressed in m/s. The fitted training statistics are listed in the supplementary material.

\section{Experiments}

\begin{figure*}[t]
\centering
\includegraphics[width=\textwidth]{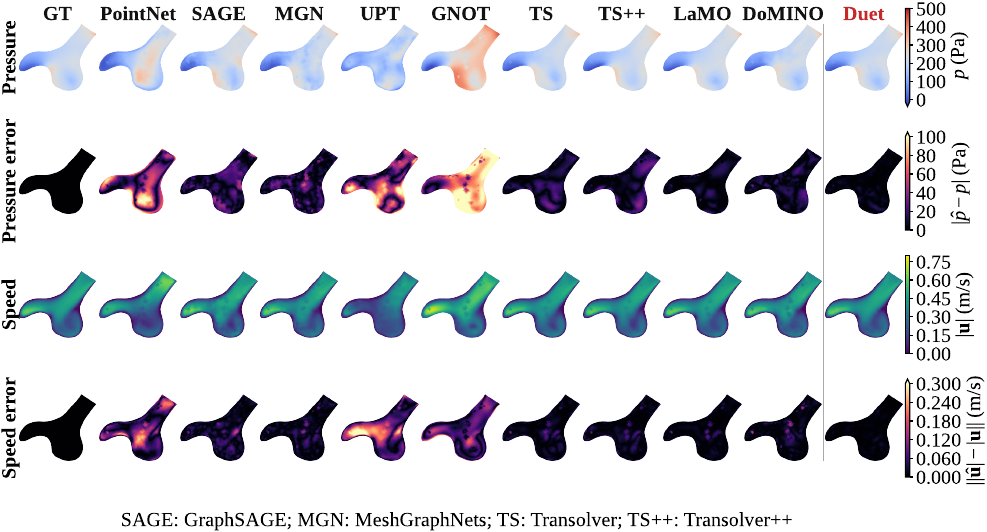}
\caption{Predicted fields and errors at $m=0.001$ kg/s, using the configurations in Table~\ref{tab:main}. Rows show pressure, absolute pressure error, speed, and absolute speed-magnitude error. All methods share the same slice and within-row color limits; triangles on the colorbars indicate saturation.}
\label{fig:qualitative}
\end{figure*}

\paragraph{Dataset and Splits.}
We evaluate 1{,}000 vascular geometries from Aneumo~\citep{li2025aneumo}, each simulated at four inlet mass flows $m\in\{0.001,0.002,0.003,0.004\}$ kg/s. The resulting 4{,}000 samples provide cell-centered pressure and velocity fields together with coordinates, volumes, wall distances, and mesh degrees. We use disjoint sets of 794 training, 103 validation, and 103 test geometries, each evaluated at the same four inlet flows. Architecture choices were developed on a separate 200-geometry subset with 183 training and 17 validation geometries. Final checkpoints are selected by the sum of validation pressure and joint-velocity relative $\ell_2$ errors.

\paragraph{Normalization and Metrics.}
Targets are normalized using the fixed training-set statistics in Eqs.~\eqref{eq:train_target_normalization}--\eqref{eq:train_inverse_normalization}. We reconstruct predictions in physical units, compute errors against the CFD reference fields for each sample, and average equally over the 412 test samples. Table~\ref{tab:main} reports relative $\ell_2$ errors for pressure, the three velocity components and joint velocity, together with MAE, pressure P99, pressure $R^2$, and parameter counts.

\paragraph{Baselines.}
We compare with PointNet~\citep{qi2017pointnet}, GraphSAGE~\citep{hamilton2017graphsage}, MeshGraphNets~\citep{pfaff2020meshgraphnets}, GNOT~\citep{hao2023gnot}, UPT~\citep{alkin2024upt}, Transolver~\citep{wu2024transolver}, Transolver++~\citep{luo2025transolverpp}, LaMO~\citep{tiwari2025lamo}, and DoMINO~\citep{ranade2025domino}. The main comparisons use the original Transolver, Transolver++, and LaMO configurations, with 0.74M, 0.64M, and 1.96M parameters, respectively. All models use the same geometry split and target statistics. The supplementary material provides their architecture and training settings.

\paragraph{Implementation Details.}
Duet uses six dual-stream blocks with total width $D=128$, pressure/velocity widths $32/96$, six coordinate-axis scans, segment length $L_s=128$, and retrieval depth $k=8$. Cross-stream exchange follows blocks 3 and 5. Training uses seed 42, a 200-epoch budget, AdamW with initial learning rate $3\times10^{-4}$ and weight decay $10^{-4}$, five warmup epochs, and cosine decay. All main-table models train for 200 epochs. Model-specific optimizers, numerical precision, batch sizes, and sampling settings are detailed in the supplementary material.

\paragraph{Main Results.}
Duet achieves the lowest pressure and joint-velocity relative $\ell_2$ errors among all nine baselines in Table~\ref{tab:main}: 0.0732 and 0.1356, improving on LaMO (the strongest baseline) by 21.27\% and 22.65\%, respectively. Duet also achieves the lowest pressure MAE and P99 and the highest pressure $R^2$. Under a complementary sample-wise target-standardization protocol using reference-field statistics to control cross-geometry scale variation, Duet attains errors of 0.0455 and 0.1286 (16.1\% and 20.0\% lower than Transolver; full results in the supplementary material).

\paragraph{Capacity-Matched Comparisons.}
At approximately 4.8M parameters on the full Aneumo benchmark, Duet reduces pressure/velocity errors by 21.00\%/20.44\% relative to Transolver and 23.45\%/26.52\% relative to Transolver++. The supplementary material reports full configurations and a learning-rate study at two parameter budgets on a separate 200-geometry development split.

\paragraph{Qualitative Results.}
Figure~\ref{fig:qualitative} compares the fields on a held-out branching geometry. Duet preserves the smooth pressure transition across the enlarged region and the high-speed flow along the narrower branch. PointNet, UPT, and GNOT show broader pressure-error regions, while the stronger baselines and Duet recover the overall pressure pattern. The velocity-error maps reveal differences near the junction and branch boundaries; Duet leaves small, localized residuals while retaining the location and extent of the high-speed region. These spatial observations complement the full-field metrics in Table~\ref{tab:main}. Three further geometries spanning low, intermediate, and high inlet flows are shown in the supplementary material.

\paragraph{Ablation Study.}
The lower part of Table~\ref{tab:main} evaluates field separation, directional exchange, and segment retrieval, with all relative increases measured against full Duet. Disabling cross-stream exchange while keeping both streams raises pressure error by 31.31\% and velocity error by 0.70\%, whereas removing SegRet raises pressure and velocity errors by 17.36\% and 12.99\%. Replacing the pressure-difference proxy with direct exchange increases errors by 15.50\% and 12.96\%, and sharing one GDN backbone increases them by 10.77\% and 9.06\%. Disabling either transfer direction also degrades both fields: removing velocity-to-pressure feedback (\emph{Only $p\to\mathbf u$}) raises pressure error by 52.60\%, while removing pressure-to-velocity transfer (\emph{Only $\mathbf u\to p$}) raises velocity error by 13.31\%. Replacing SegRet with parameter-matched global pooling raises pressure and velocity errors by 14.21\% and 15.18\%. Overall, cross-stream exchange contributes most strongly to pressure accuracy, while segment retrieval and directional coupling work together with field-specific propagation to improve both fields.

\paragraph{Aircraft CFD.}
We further evaluate Duet on Double-Delta aircraft CFD, training separate models with that dataset's geometry split and training-set target statistics. On 144 test cases covering 16 unseen geometries and nine angles of attack, Duet reduces $C_p$ and velocity relative $\ell_2$ errors by 11.35\% and 18.18\% relative to Transolver. This extends the evaluation from vascular flows to external aerodynamics. Full settings and results are in the supplement.

\paragraph{Computational Cost.}
Duet provides sub-second field prediction on large native meshes. On an H800, its mean forward latency across 16 meshes is 448.7 ms; at 139,278 cells, it takes 834.5 ms, uses 2.22 GiB, and requires 2.79 TFLOPs. The 4.80M Transolver takes 201.8 ms, uses 0.78 GiB, and requires 1.43 TFLOPs, while Duet reduces pressure and velocity errors by 21.00\% and 20.44\%. For context, Aneumo reports approximately 45 minutes to 2 hours per CFD case on 24 CPU cores~\citep{li2025aneumo}. Sub-second predictions enable repeated field evaluation across geometries and inlet conditions. Full scaling measurements and the SegRet cost breakdown are provided in the supplementary material.

\section{Conclusion}

We introduced Duet, a physics-inspired dual-stream recurrent solver for coupled pressure--velocity prediction on unstructured meshes. Bidirectional Gated Delta scans and multi-axis segment retrieval support long-range communication, while asymmetric exchanges connect field-specific pressure and velocity states. Experiments on Aneumo and Double-Delta aircraft CFD demonstrate improved prediction across distinct geometries. Capacity comparisons and ablations further show the contributions of field separation, segment retrieval, and directional coupling to the overall performance. Future work will extend the model to transient dynamics and broader boundary conditions, and explore geometry representations that preserve absolute scale and account for changes in orientation.

\section*{Acknowledgments}
This work was supported by the National Natural Science Foundation of China (Grant No. 82394432 and 92249302), and the Shanghai Municipal Science and Technology Major Project (Grant No. 2023SHZDZX02).
This research was supported by AI for Science Program, Shanghai Municipal Commission of Economy and Information (No. 2025-GZL-RGZN-BTBX-01008).
This research was supported by the NovaInspire platform of Shanghai Academy of Artificial Intelligence for Science.
The computations in this research were performed using the CFFF platform of Fudan University.

\bibliography{aaai2027}

\clearpage
\appendix
\setcounter{table}{0}
\renewcommand{\thetable}{S\arabic{table}}
\setcounter{figure}{0}
\renewcommand{\thefigure}{S\arabic{figure}}
\setcounter{equation}{0}
\renewcommand{\theequation}{S\arabic{equation}}
\setcounter{algorithm}{0}
\renewcommand{\thealgorithm}{S\arabic{algorithm}}

\section{Supplementary Material}
This supplementary material provides full dataset and preprocessing definitions, sensitivity studies, architectural and training configurations, complexity and runtime analyses, additional capacity and aircraft CFD evaluations, and qualitative visualizations. Results under the fixed training-set target-normalization protocol (main paper) and the complementary sample-wise reference-statistics protocol are presented in separate sections.

\subsection{Dataset and Preprocessing}

\paragraph{Source data and experimental subset.}
Aneumo~\citep{li2025aneumo} is an open-source aneurysm CFD resource comprising
10{,}660 synthetic vascular geometries generated from 427 real aneurysm
geometries and 85{,}280 simulations under eight steady mass-flow conditions.
The source simulations use unstructured polyhedral meshes and model blood as
an incompressible Newtonian fluid with density
$1050~\mathrm{kg\,m^{-3}}$ and dynamic viscosity
$0.00345~\mathrm{Pa\,s}$; the vessel walls are rigid and no-slip, with a
prescribed mass-flow inlet and zero relative pressure at the outlet. Full
dataset-generation details are given by \citet{li2025aneumo}. Our experiments
use a fixed subset of 1{,}000 geometries and four available inlet mass-flow
conditions, $m\in\{0.001,0.002,0.003,0.004\}~\mathrm{kg\,s^{-1}}$, yielding
4{,}000 geometry--condition samples. For each sample, we read cell-centered
kinematic pressure and the three-component velocity field from the OpenFOAM
VTU output. The geometry-level partitioning of these samples is described in
the main paper.

\paragraph{Native-mesh representation.}
We retain every cell of each native unstructured mesh, without interpolation,
voxelization, or cell subsampling. Let $\mathbf{c}_{s,i}\in\mathbb{R}^3$ and
$V_{s,i}>0$ denote the centroid and volume of cell $i$ in geometry $s$.
Let $\mathcal{B}_s$ be the boundary-surface point set returned by
\texttt{mesh.extract\_surface().points}. The distance feature is the Euclidean
distance from the cell centroid to the closest extracted boundary point,
\begin{equation}
  d_{s,i}
  =
  \min_{\mathbf{b}\in\mathcal{B}_s}
  \lVert\mathbf{c}_{s,i}-\mathbf{b}\rVert_2 .
  \label{eq:wall_distance}
\end{equation}
Because the extracted surface is not separated by boundary type,
$\mathcal{B}_s$ may include inlet and outlet points in addition to vessel-wall
points. We retain the name ``wall distance'' to match the dataset field.

Two polyhedral cells are adjacent when they share a mesh face. Defining
\begin{align}
  A_{s,ij}
  &=
  \begin{cases}
    1, & \text{if cells $i$ and $j$ share a face},\\
    0, & \text{otherwise},
  \end{cases}
  \label{eq:cell_degree}
  \\
  r_{s,i}
  &=\sum_j A_{s,ij},
\end{align}
gives the adjacency degree $r_{s,i}$. Preprocessing also caches the inverse
permutations associated with the six scan orderings
$\{x^+,x^-,y^+,y^-,z^+,z^-\}$, obtained by sorting cell centroids in ascending
and descending order along each Cartesian axis.

\paragraph{Input transformations.}
For any scalar cell feature $q_{s,i}$, define geometry-wise standardization as
\begin{equation}
  \mathcal{Z}_s(q_{s,i})
  =
  \frac{q_{s,i}-\mu_s(q)}
       {\sigma_s(q)+10^{-8}},
  \quad
  \mu_s(q)=\frac{1}{N_s}\sum_{i=1}^{N_s}q_{s,i}.
  \label{eq:geometry_zscore}
\end{equation}
Here, $\sigma_s(q)$ is the standard deviation of $q$ over the cells of
geometry $s$.
The input features are
\begin{align}
  \widetilde c_{s,i,k}
  &=\mathcal{Z}_s(c_{s,i,k}),
  && k\in\{x,y,z\},\\
  \widetilde V_{s,i}
  &=\mathcal{Z}_s\!\left(\log(V_{s,i}+10^{-20})\right),\\
  \widetilde d_{s,i}
  &=\mathcal{Z}_s\!\left((d_{s,i}+10^{-10})^{-0.6}\right),\\
  \widetilde r_{s,i}
  &=\mathcal{Z}_s\!\left(\log(r_{s,i}+0.5)\right),\\
  \widetilde m_s
  &=\frac{m_s-0.001}{0.004-0.001}.
  \label{eq:input_preprocessing}
\end{align}
The scalar $\widetilde m_s$ is broadcast to all cells. Thus, the informative
inputs shared by Duet and all baselines are the cell coordinates, volume,
wall distance, cell degree, and prescribed mass-flow condition. These
transformations use only geometry and the boundary condition, not the pressure
or velocity targets.

\paragraph{Geometry-level split.}
The fixed split contains 794 training, 103 validation, and 103 test geometries
(seed 42). All four mass-flow conditions belonging to a geometry remain in
the same partition. The three sets of geometry identifiers are mutually
disjoint, and the test partition contains exactly $103\times4=412$
geometry--condition samples.

\subsection{Sensitivity Studies}

These development sensitivity experiments use sample-wise reference-statistics target normalization. We select the ordering strategy, scan directions, pressure--velocity channel allocation, segment length $L_s$, retrieval depth $k$, coupling interval $K$, and pressure-to-velocity proxy construction on a fixed 200-geometry development subset drawn from the same 1{,}000-geometry collection (183 training and 17 validation geometries; 732 and 68 geometry--condition samples). The combined validation error $\mathrm{rL2}_p+\mathrm{rL2}_{\mathbf u}$ is the primary selection criterion; when differences are small, we additionally consider segment resolution and retrieval coverage. These choices are completed before the full 1{,}000-geometry experiments, in which the configuration is held fixed and the validation partition is used only for early stopping and checkpoint selection. The asymmetric $D_p\!:\!D_v=32\!:\!96$ allocation allocates 32 pressure channels and a shared 96-channel velocity backbone, split into three groups at the prediction heads. Table~\ref{tab:sensitivity} collects the retained development results; bold values denote the final configuration rather than necessarily the numerical minimum of each block.

\begin{table}[t]
\centering
\small
\setlength{\tabcolsep}{3pt}
\begin{tabular}{@{}llcc@{}}
\toprule
Category & Setting & $\mathrm{rL2}_p$ & $\mathrm{rL2}_{\mathbf u}$ \\
\midrule
\multirow{3}{*}{Ordering}
 & \textbf{Coordinate (6 directions)} & \textbf{0.0329} & \textbf{0.1038} \\
 & Spectral (4 directions)             & 0.0608 & 0.1806 \\
 & Hilbert (6 directions)              & 0.0685 & 0.1905 \\
\midrule
\multirow{3}{*}{Scan directions}
 & 3 (coordinate)          & 0.0353 & 0.1147 \\
 & \textbf{6 (coordinate)} & \textbf{0.0329} & \textbf{0.1038} \\
 & 8 (mixed)               & 0.0337 & 0.1045 \\
\midrule
\multirow{3}{*}{Segment length $L_s$}
 & \textbf{128} & \textbf{0.0354} & \textbf{0.1130} \\
 & 256          & 0.0346 & 0.1133 \\
 & 512          & 0.0346 & 0.1123 \\
\midrule
\multirow{3}{*}{Retrieval depth $k$}
 & 4          & 0.0356 & 0.1119 \\
 & \textbf{8} & \textbf{0.0354} & \textbf{0.1130} \\
 & 16         & 0.0369 & 0.1138 \\
\midrule
\multirow{2}{*}{Coupling interval $K$}
 & \textbf{2} & \textbf{0.0337} & \textbf{0.1092} \\
 & 3          & 0.0368 & 0.1144 \\
\midrule
\multirow{6}{*}{$p\!\to\!\mathbf{u}$ proxy}
 & None                    & 0.0313 & 0.1006 \\
 & Finite difference       & 0.0307 & 0.1011 \\
 & Segment mean            & 0.0313 & 0.1026 \\
 & Graph-based             & 0.0313 & 0.0993 \\
 & \textbf{Learned difference} & \textbf{0.0306} & \textbf{0.0985} \\
 & Three-axis difference   & 0.0315 & 0.1030 \\
\bottomrule
\end{tabular}
\caption{Hyperparameter selection on the fixed 200-geometry development subset of the 1{,}000-geometry collection. ``Mixed'' uses both coordinate and Hilbert orderings. Lower is better. Bold indicates the configuration subsequently fixed for the main experiments.}
\label{tab:sensitivity}
\end{table}

Coordinate ordering substantially outperforms spectral and Hilbert alternatives, while six coordinate directions improve the combined error over both the three-direction and eight-direction mixed variants. The segment-length scores lie within 0.0015, so we retain $L_s=128$ to preserve finer segment-level spatial detail. Similarly, $k=4$ and $k=8$ differ by less than 0.001, whereas $k=16$ degrades both fields; we use $k=8$ to provide broader retrieved context without the degradation observed at 16. Coupling every two blocks is preferable to every three blocks, and the learned ordered-difference proxy gives the lowest combined error among the tested transfer constructions. These studies yield the reported six-direction coordinate ordering, $D_p\!:\!D_v=32\!:\!96$, $L_s=128$, $k=8$, $K=2$, and learned-proxy configuration used in the main experiments.

\subsection{Architecture and Training Configuration}

Table~\ref{tab:duet_config} specifies the Duet configuration used for the
reported results. Each coordinate ordering has an independent GDN layer. Since
all six candidate orderings are active, the sample-level router assigns fusion
weights but does not sparsify the scans.

\begin{table}[t]
\centering
\small
\setlength{\tabcolsep}{4pt}
\begin{tabular}{@{}>{\raggedright\arraybackslash}p{0.30\columnwidth}
                    >{\raggedright\arraybackslash}p{0.64\columnwidth}@{}}
\toprule
Component & Reported setting \\
\midrule
Shared encoder & width 128; four Linear--SiLU branches \\
Stream widths & $D_p=32$, $D_v=96$ \\
Dual-stream blocks & $L_b=6$; coupling interval $K=2$ \\
GDN orderings & $x^\pm,y^\pm,z^\pm$; independent parameters \\
GDN heads & pressure $4\times8$; velocity $4\times24$ \\
GDN local convolution & kernel size 4 on Q/K/V \\
CPE and local kernels & $3$ and $7$ (pressure); $5$ (velocity) \\
FFN & $4\times$ expansion; GELU \\
SegRet & axes $x^+,y^+,z^+$; $L_s=128$; top-$k=8$ \\
SegRet fusion & mean summary; sample-level axis gate \\
$p\to\mathbf{u}$ & $x^+$ ordered-difference proxy; learned depthwise kernel of size 5; 4 CrossDelta heads \\
$\mathbf{u}\to p$ & direct velocity latent; 4 CrossDelta heads \\
Prediction heads & LN--Linear--GELU--Linear \\
Dropout & $0$ \\
\bottomrule
\end{tabular}
\caption{Architecture configuration used for the reported Duet results.}
\label{tab:duet_config}
\end{table}

The sample-wise normalization experiments train with batch size $1$ using AdamW, an initial learning rate of $3\times10^{-4}$, weight decay $10^{-4}$, five epochs of linear warmup, and cosine learning-rate decay. Gradients are clipped to an $\ell_2$ norm of $1.0$. Training runs for at most 200 epochs and stops early after 30 epochs without validation improvement.

\paragraph{Sample-wise target normalization protocol.}
For each geometry--condition sample $s$, we use eight scalar distribution
summaries: the pressure mean and standard deviation
$(\mu_{p,s},\sigma_{p,s})$, together with the component-wise velocity means
and standard deviations $(\mu_{c,s},\sigma_{c,s})$ for
$c\in\{u,v,w\}$. Each statistic is computed over all $N_s$ mesh cells of the
corresponding reference field. The targets supplied to the network are
\begin{align}
  z_{p,s,i}
  &=\frac{p_{s,i}-\mu_{p,s}}{\sigma_{p,s}}, \\
  z_{c,s,i}
  &=\frac{c_{s,i}-\mu_{c,s}}{\sigma_{c,s}},
  \qquad c\in\{u,v,w\},
  \label{eq:target_standardization}
\end{align}
where the implementation adds $10^{-8}$ to each standard deviation for
numerical stability. Let
$\mathbf{Z}_s=[\mathbf{z}_{p,s},\mathbf{z}_{u,s},
\mathbf{z}_{v,s},\mathbf{z}_{w,s}]$ and let
$\widehat{\mathbf{Z}}_s=[\mathbf{o}_{p,s},\mathbf{o}_{u,s},
\mathbf{o}_{v,s},\mathbf{o}_{w,s}]$ collect the four direct head outputs in
Eq.~\eqref{eq:heads}. The training objective is
\begin{equation}
  \mathcal{L}_s(\theta)
  =
  \frac{\lVert\widehat{\mathbf{Z}}_s-\mathbf{Z}_s\rVert_F}
       {\lVert\mathbf{Z}_s\rVert_F+10^{-8}}.
  \label{eq:loss}
\end{equation}
The final predictions are restored to physical units as
\begin{align}
  \hat{p}_{s,i}
  &=\mu_{p,s}+\sigma_{p,s}o_{p,s,i}, \\
  \hat{c}_{s,i}
  &=\mu_{c,s}+\sigma_{c,s}o_{c,s,i},
  \qquad c\in\{u,v,w\}.
  \label{eq:inverse_standardization}
\end{align}
Accordingly, $\mathbf{o}_p$ and $\mathbf{o}_{\mathbf u}$ are direct network
outputs, whereas $\hat{\mathbf p}$ and $\hat{\mathbf u}$ consistently denote
the final physical-field predictions in the main paper.

\paragraph{Inference-time inverse-normalization statistics (sample-wise protocol).}
We refer to the eight target-derived statistics above as distribution-level
metadata. They are not inferred by Duet and are not
cell-wise network inputs. In our evaluation protocol, they are supplied with
each held-out sample and are used only to define the standardized target space
and to restore the output scale and offset. This is sample-wise target
normalization with sample-specific inverse-normalization statistics, rather
than normalization by a single set of training-set constants. Thus,
the neural network itself receives only the geometry and inlet condition,
whereas reconstruction in physical units additionally assumes these
statistics at the inverse-transformation stage. They contain no spatial
correspondence or cell-level field values, but they do specify the global
offset and scale of each target component and are therefore informative
metadata. Duet and all baselines use exactly the same normalization and
inverse-transformation protocol. Table~\ref{tab:original_protocol_complete} therefore isolates architectural differences under this shared scale-normalized protocol.

OpenFOAM provides kinematic pressure $p/\rho$ for incompressible flow; we
convert it to gauge pressure using $\rho=1050~\mathrm{kg\,m^{-3}}$ when
reporting pressure MAE, P99, and visualizations.

The sample-wise protocol experiments are conducted on a single NVIDIA H800 GPU under Linux using Python 3.11.15, PyTorch 2.6.0 with CUDA 12.4, \texttt{flash-linear-attention} 0.4.2, and PyTorch Geometric 2.7.0. The complete codebase, including preprocessing, training, evaluation, configuration files, geometry-level split indices, and the full Conda environment specification, will be made publicly available upon publication.

\subsection{Complexity Analysis}

Let $C=6$ be the number of coordinate scans, $A=3$ the number of SegRet axes,
$S=\lceil N/L_s\rceil$ the number of segments, and $H_p,H_v$ and $d_p,d_v$
the GDN head counts and head dimensions of the two streams. For one
dual-stream block, the recurrent scans cost
\begin{equation}
  T_{\mathrm{GDN}}
  =
  \mathcal{O}\!\left(
  CN\!\left[
  D_p^2+D_v^2+H_pd_p^2+H_vd_v^2
  \right]\right),
  \label{eq:gdn_complexity}
\end{equation}
which is linear in the number of cells. Including feature projections, the
multi-axis retrieval cost is
\begin{equation}
  \begin{aligned}
  T_{\mathrm{SegRet}}
  &=
  \mathcal{O}\!\Big(
  A\big[N(D_p^2+D_v^2)\\
  &\qquad
  +NS(D_p+D_v)+Nk(D_p+D_v)\big]\Big).
  \end{aligned}
  \label{eq:segret_complexity}
\end{equation}
The complete $N\times S$ score matrix is formed before top-$k$ selection, so
top-$k$ reduces the subsequent gather and aggregation cost but not the
$NS(D_p+D_v)$ score term. At a coupling block, the two CrossDelta pathways
cost
\begin{equation}
  T_{\mathrm{CrossDelta}}
  =
  \mathcal{O}\!\left(
  N(D_pD_v+D_p^2+D_v^2)
  \right),
  \label{eq:crossdelta_complexity}
\end{equation}
and are likewise linear in $N$. Thus, GDN and CrossDelta scale linearly with
mesh size, whereas SegRet contributes the non-linear
$\mathcal{O}(AN^2(D_p+D_v)/L_s)$ term. Its dominant score storage is
$\mathcal{O}(NS)$ per sequentially processed axis, in addition to token and
top-$k$ activations. Relative to one dense token-to-token score matrix, the
three-axis score-interaction count is reduced by approximately $L_s/A$; for
$L_s=128$ and $A=3$, this factor is about $42.7$. Direct wall-clock latency, memory, and FLOPs measurements are reported in Table~\ref{tab:cost_full}.

\subsection{Evaluation Metrics}

All metrics are computed per geometry-condition sample on de-normalized physical
fields.  For a field $c\in\{p,u,v,w,\mathbf{u}\}$ in sample $s$, let
$\widehat{\mathbf{y}}_s,\mathbf{y}_s\in\mathbb{R}^{M_s}$ be the flattened
prediction and target, $\mathbf{e}_s=\widehat{\mathbf{y}}_s-\mathbf{y}_s$, and
$\bar y_s=M_s^{-1}\sum_j y_{s,j}$.  We compute
\begin{align}
  \mathrm{rL2}_s &=
  \frac{\lVert\mathbf{e}_s\rVert_2}
       {\lVert\mathbf{y}_s\rVert_2+\varepsilon}, \\
  \mathrm{MAE}_s &= \frac{1}{M_s}\sum_{j=1}^{M_s}|e_{s,j}|, \\
  \mathrm{P99}_s &= Q_{0.99}\!\left(\{|e_{s,j}|\}_{j=1}^{M_s}\right), \\
  R_s^2 &= 1-
  \frac{\sum_j e_{s,j}^2}
       {\sum_j(y_{s,j}-\bar y_s)^2},
  \qquad \varepsilon=10^{-8}.
  \label{eq:supp_metrics}
\end{align}
Here $M_s=N_s$ for scalar fields and $M_s=3N_s$ for the joint velocity
$\mathbf{u}$, so joint-velocity reductions are element-wise over all cells and
components.  P99 uses the linear-interpolation $0.99$ quantile.  Each reported
metric $\mathcal{M}$ is the equal-weight arithmetic mean over the $S=412$ test
samples,
\begin{equation}
  \overline{\mathcal{M}}=\frac{1}{S}\sum_{s=1}^{S}\mathcal{M}_s,
  \qquad S=412,
  \label{eq:supp_metric_aggregation}
\end{equation}
with no weighting by mesh cell count.

\subsection{Complete Sample-Wise Protocol Comparison}
Table~\ref{tab:original_protocol_complete} reports the full comparison under sample-wise reference-field target normalization, which controls for cross-geometry field-scale variation. Because this protocol assumes per-sample reference statistics at inverse transformation, its metrics are reported separately from the fixed training-set statistics protocol used in the main paper.

\begin{table*}[t]
\centering
\setlength{\tabcolsep}{2.5pt}
\begin{tabular*}{\textwidth}{@{\extracolsep{\fill}}lc ccccc cc c c@{}}
\toprule
\multirow{2}{*}{\textbf{Model}}
 & \textbf{\#Params}
 & \multicolumn{5}{c}{\textbf{Relative $L_2$ Error $(\downarrow)$}}
 & \multicolumn{2}{c}{\textbf{MAE $(\downarrow)$}}
 & \textbf{P99 $(\downarrow)$}
 & \textbf{$R^2_p$ $(\uparrow)$} \\
\cmidrule(lr){3-7}\cmidrule(lr){8-9}
 & (M)
 & $p$ & $u$ & $v$ & $w$ & $\mathbf{u}$
 & $p$ (Pa) & $\mathbf{u}$ (m/s)
 & $p$ (Pa)
 &  \\
\midrule
\rowcolor[gray]{0.93}
\multicolumn{11}{@{}l}{\textbf{\textit{Point-based models}}} \\
PointNet      & 0.23  & 0.1167 & 0.3135 & 0.3220 & 0.3094 & 0.3065 & 21.00 & 0.0343 & 87.05 & 0.9356 \\
\addlinespace[2pt]
\rowcolor[gray]{0.93}
\multicolumn{11}{@{}l}{\textbf{\textit{Graph-based models}}} \\
GraphSAGE     & 0.37  & 0.0775 & 0.2061 & 0.2125 & 0.2004 & 0.2000 & 14.28 & 0.0223 & 60.38 & 0.9708 \\
MeshGraphNets & 2.33  & 0.0735 & 0.1951 & 0.1969 & 0.1925 & 0.1896 & 13.44 & 0.0196 & 63.11 & 0.9714 \\
\addlinespace[2pt]
\rowcolor[gray]{0.93}
\multicolumn{11}{@{}l}{\textbf{\textit{Transformer-based models}}} \\
UPT           & 28.39 & 0.1071 & 0.2842 & 0.2850 & 0.2754 & 0.2740 & 17.96 & 0.0289 & 82.11 & 0.9386 \\
GNOT          & 19.38 & 0.0755 & 0.2275 & 0.2349 & 0.2253 & 0.2226 & 11.34 & 0.0224 & 51.35 & 0.9711 \\
Transolver    & 0.74  & 0.0542 & 0.1648 & 0.1687 & 0.1619 & 0.1607 & 9.98 & 0.0180 & 42.11 & 0.9846 \\
\midrule
\rowcolor[gray]{0.93}
\multicolumn{11}{@{}l}{\textbf{\textit{Duet and component ablations}}} \\
\textbf{Duet (full)}
                       & 4.86 & \textbf{0.0455} & \textbf{0.1322} & \textbf{0.1364} & \textbf{0.1294} & \textbf{0.1286}
                       & \textbf{8.19} & \textbf{0.0140} & \textbf{36.33} & \textbf{0.9887} \\
\;\;$-$ cross-coupling
                       & 4.79 & 0.0628 & 0.1374 & 0.1415 & 0.1370 & 0.1348
                       & 11.24 & 0.0148 & 49.88 & 0.9798 \\
\;\;$-$ cross-coupling $-$ retrieval
                       & 3.64 & 0.0634 & 0.1392 & 0.1433 & 0.1366 & 0.1355
                       & 11.13 & 0.0148 & 50.61 & 0.9796 \\
\bottomrule
\end{tabular*}
\caption{Test performance on Aneumo under the complementary sample-wise reference-field target-normalization protocol, averaged over 412 samples. Results are reported separately from the fixed training-set statistics protocol in Table~\ref{tab:main} of the main paper. The two ablations shown here are nested.}
\label{tab:original_protocol_complete}
\end{table*}

\begin{figure*}[t]
\centering
\includegraphics[width=\textwidth]{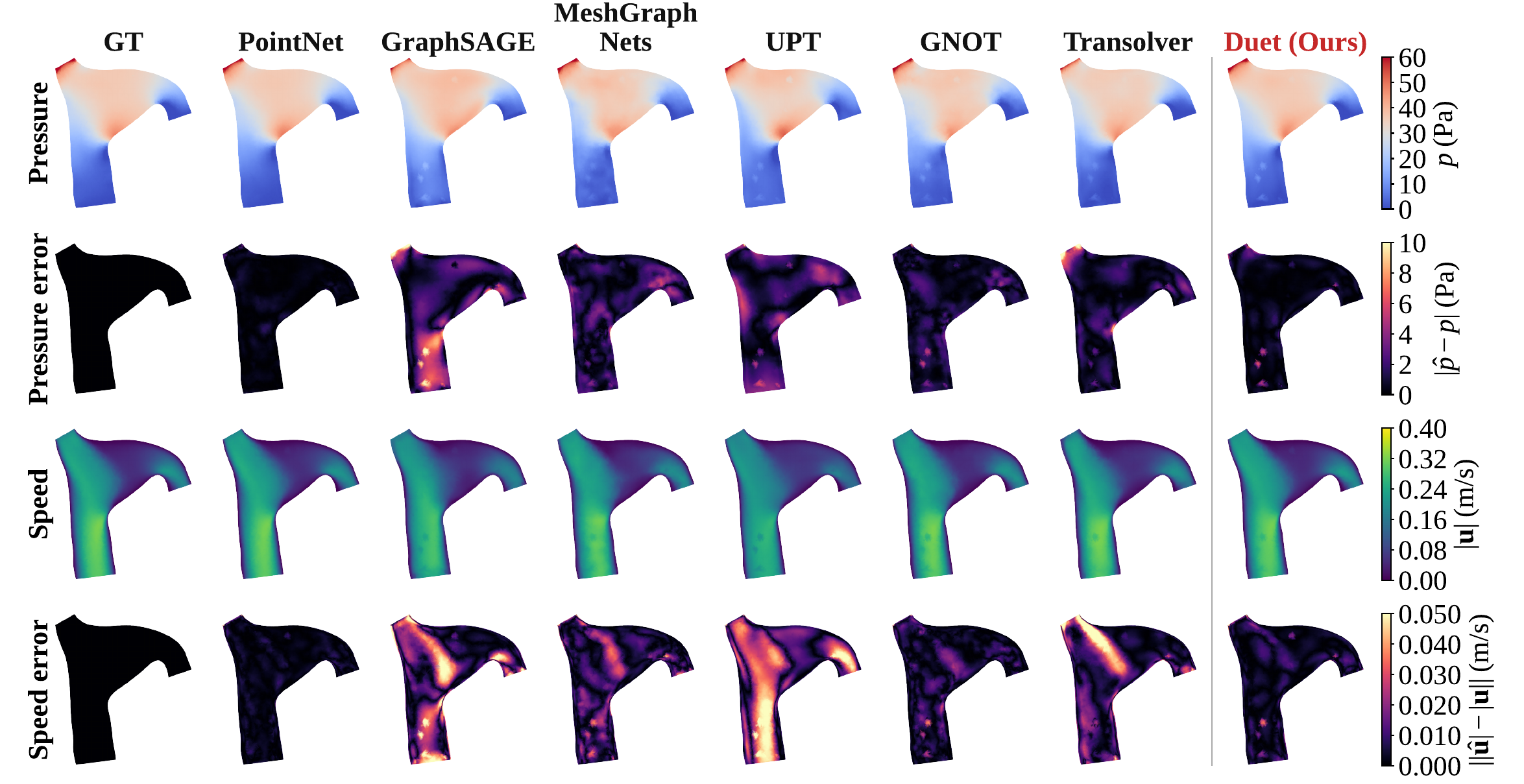}
\caption{Predicted fields and errors at $m=0.001$ kg/s under sample-wise reference-field normalization. Rows show pressure, absolute pressure error, speed, and absolute speed-magnitude error, with shared color scales across methods.}
\label{fig:original_qualitative}
\end{figure*}

\paragraph{Baselines.}

We compare Duet with six representative neural solvers covering point-based, graph-based, and Transformer architectures: PointNet \citep{qi2017pointnet}, GraphSAGE \citep{hamilton2017graphsage}, MeshGraphNets \citep{pfaff2020meshgraphnets}, GNOT \citep{hao2023gnot}, UPT \citep{alkin2024upt}, and Transolver \citep{wu2024transolver}. All baselines use the same train/val/test split, the same four inlet mass-flow values, and the same sample-wise target standardization protocol as Duet. To make capacity comparisons informative, Transolver is configured with hidden width 128, 8 attention heads, 6 layers, and 32 physics-attention slices, matching Duet's hidden width; GNOT uses 256-dimensional features and 8 layers; UPT uses 512-dimensional features, 6 layers, and 32 latent tokens; GraphSAGE uses 128-dimensional features and 8 message-passing layers; PointNet uses a compact 16-dimensional setting from the official baseline.

\paragraph{Implementation Details.}
The default Duet model uses hidden width $D=128$, split into pressure and velocity streams of dimensions $D_p=32$ and $D_v=96$, with six dual-stream blocks and cross-stream coupling every two blocks. We use forward and reverse Gated Delta scans along the three coordinate axes, together with multi-axis SegRet using segment length $L_s=128$ and retrieval depth $k=8$. Duet is trained with AdamW for up to 200 epochs using an initial learning rate of $3\times10^{-4}$ and a joint relative-$\ell_2$ objective in the standardized target space. Complete normalization, optimization, unit-conversion, and hardware details are given in the preceding sections.

\paragraph{Main Results.}

Table~\ref{tab:original_protocol_complete} compares Duet, six baselines, and two nested ablations using field-wise and joint-velocity relative $\ell_2$, MAE, P99, pressure $R^2$, and parameter count. All metrics are computed per sample on de-normalized physical fields and averaged equally over the 412 test samples using Eqs.~\eqref{eq:supp_metrics}--\eqref{eq:supp_metric_aggregation}. Transolver is the strongest baseline, but Duet lowers pressure and joint-velocity relative $\ell_2$ errors by $16.1\%$ and $20.0\%$, respectively, reduces pressure MAE from $9.98$ to $8.19$ Pa, velocity MAE from $0.0180$ to $0.0140$ m$\cdot$s$^{-1}$, and pressure P99 from $42.11$ to $36.33$ Pa, and raises $R^2_p$ from $0.9846$ to $0.9887$.

The nested ablations identify cross-stream coupling as the main contributor to pressure accuracy: removing it degrades pressure relative $\ell_2$ from $0.0455$ to $0.0628$, P99 from $36.33$ to $49.88$ Pa, and $R^2_p$ from $0.9887$ to $0.9798$, while further removing retrieval yields $0.0634$, $50.61$ Pa, and $0.9796$, respectively, and reduces the parameter count from $4.79$M to $3.64$M. Thus, cross-stream exchange drives most of the pressure gain, with a comparatively modest incremental effect from retrieval; additional sensitivities to ordering, scan directions, segment length, retrieval depth, coupling interval, and pressure-gradient construction are reported in the supplementary sensitivity table.

\paragraph{Qualitative Results.}

The sample-wise protocol error maps in Fig.~\ref{fig:original_qualitative} show that discrepancies concentrate in regions of strong spatial variation. For pressure, several baselines exhibit broad errors along the lower stem and inner curved junction, whereas Transolver and Duet better recover the global transition; Duet leaves the most confined residuals. For velocity, several baselines displace or over-smooth the high-speed region along the bend, while Duet better preserves its location and extent. Together, these observations indicate that Duet captures the global pressure trend and localized velocity structure simultaneously. Its remaining errors are localized near boundaries and junctions, consistent with the aggregate gains in Table~\ref{tab:original_protocol_complete}.

\subsection{Additional Qualitative Results (Sample-Wise Protocol)}

\begin{figure*}[t]
  \centering
  \includegraphics[width=\textwidth]{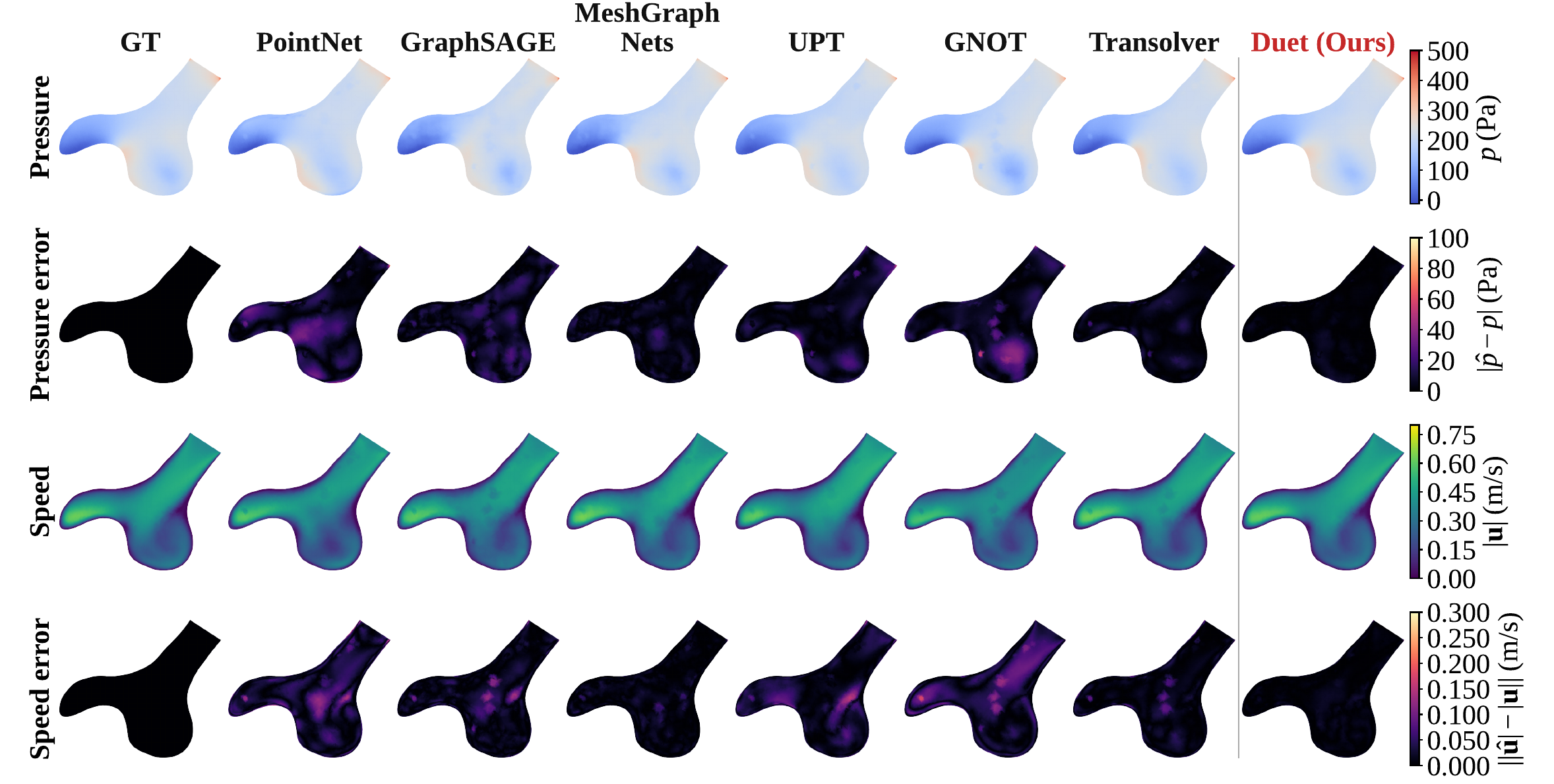}
  \caption{Low-flow qualitative comparison at $m=0.001~\mathrm{kg\,s^{-1}}$. All methods are evaluated on
  the same geometry-centered slice, and all columns within a row share one
  color scale. Darker error-map regions indicate smaller pointwise absolute
  errors.}
  \label{fig:supp_geometry_a}
\end{figure*}

\begin{figure*}[t]
  \centering
  \includegraphics[width=\textwidth]{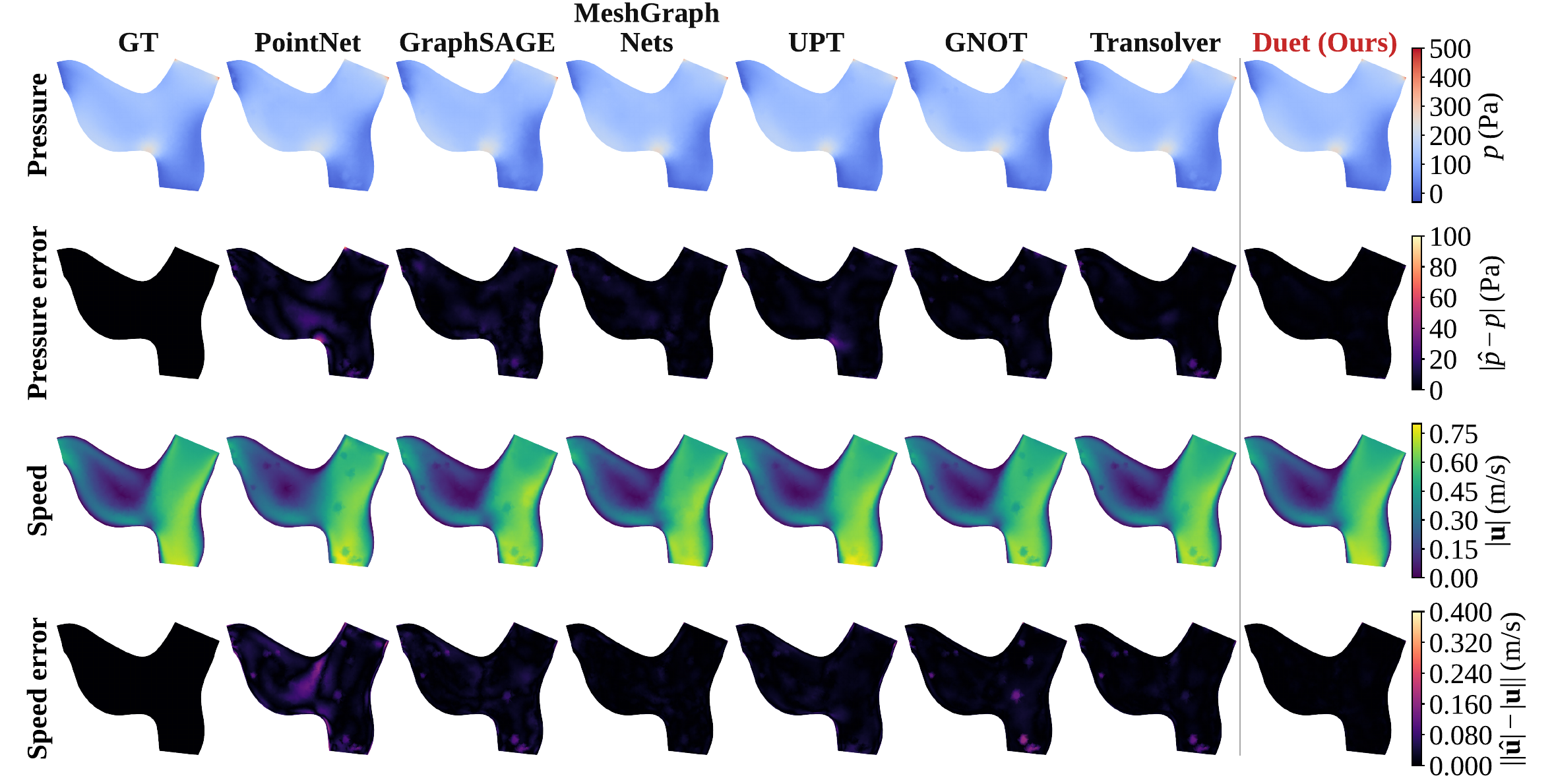}
  \caption{Intermediate-flow qualitative comparison at $m=0.002~\mathrm{kg\,s^{-1}}$. The layout, slice
  construction, and within-row color-scale sharing follow
  Fig.~\ref{fig:supp_geometry_a}.}
  \label{fig:supp_geometry_b}
\end{figure*}

\begin{figure*}[t]
  \centering
  \includegraphics[width=\textwidth]{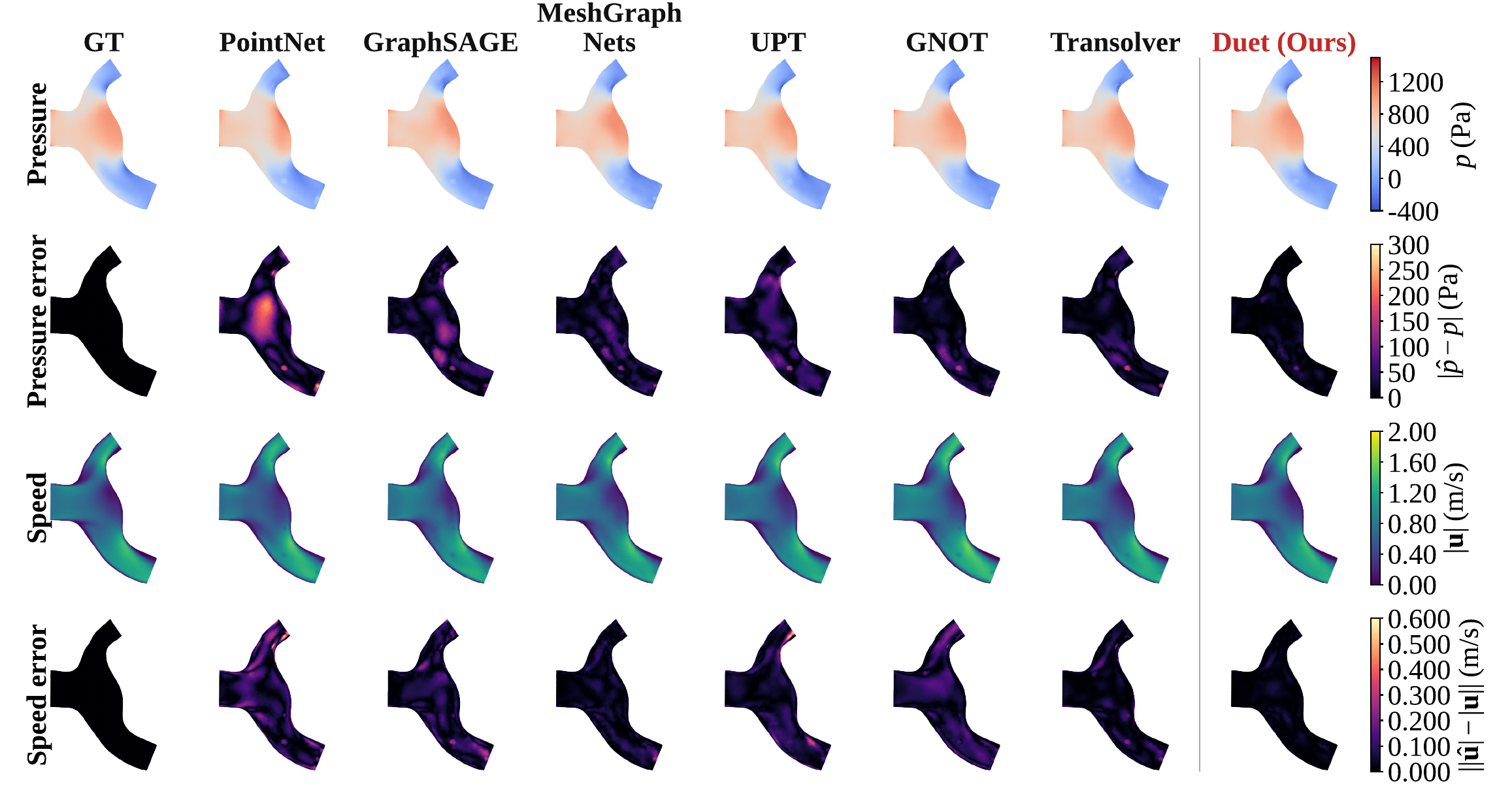}
  \caption{High-flow qualitative comparison at $m=0.004~\mathrm{kg\,s^{-1}}$. This example has substantially
  larger pressure and velocity ranges than the preceding geometries; scales
  are therefore set for this geometry while remaining shared across methods
  within each row.}
  \label{fig:supp_geometry_c}
\end{figure*}

\paragraph{Selection and rendering protocol.}
To complement the single geometry in Fig.~\ref{fig:original_qualitative},
Figs.~\ref{fig:supp_geometry_a}--\ref{fig:supp_geometry_c} present three
additional held-out geometries. We
pair the three geometries with low, intermediate, and high inlet mass-flow
conditions to span distinct physical-field ranges. For each geometry, a
deterministic plane through the geometry center
is obtained from its principal coordinate directions; the same plane and
sampled cells are then used for the reference field and every model. 

The column order is GT, PointNet, GraphSAGE, MeshGraphNets, UPT, GNOT,
Transolver, and Duet. The rows show pressure, pointwise absolute pressure
error, velocity magnitude, and pointwise absolute velocity-magnitude error.
Within a given geometry and row, the color limits are shared by all methods, so
both the spatial support and magnitude of the displayed errors are directly
comparable. Color limits are determined separately for different geometries,
because pressure and velocity ranges vary substantially with geometry and
inlet flow; the corresponding physical units and limits are reported by each
color bar.

\paragraph{Geometry-wise observations.}
At the lowest flow rate (Fig.~\ref{fig:supp_geometry_a}), all methods recover the
large-scale pressure transition and the principal high-velocity region, but
their local residual patterns differ. PointNet, UPT, and GNOT exhibit broader
pressure and velocity error regions, whereas the residuals of MeshGraphNets,
Transolver, and Duet are more spatially confined. Duet most closely preserves
both the smooth pressure variation across the enlarged region and the
localized velocity pattern around the curved branch, with predominantly dark
error maps away from local geometric transitions.

The intermediate-flow example (Fig.~\ref{fig:supp_geometry_b}) contains a broad
curved region connected to a narrower branch. The reference velocity changes
markedly across this transition. Duet reproduces the global pressure field and
the spatial velocity-magnitude variation without introducing a broad
interior error band. Its remaining errors concentrate near the junction and
boundary regions where the field varies most rapidly. MeshGraphNets and
Transolver are also competitive on this geometry, while the other baselines show
more spatially extended residuals in at least one of the two fields.

The high-flow example (Fig.~\ref{fig:supp_geometry_c}) tests a larger dynamic
range, including both positive and negative gauge-pressure regions and a peak
velocity near $2~\mathrm{m\,s^{-1}}$. Duet follows the global pressure
transition across the bifurcating geometry and retains the high-speed branch
structure. Its pressure and velocity-magnitude residuals remain localized and
are generally lower in intensity than those of the baselines, despite the
larger absolute scales. This example also illustrates why a single fixed color
range across all geometries would obscure low-flow structure or saturate the
high-flow fields.

\paragraph{Cross-geometry interpretation.}
Across these held-out examples, Duet's advantage is reflected in both lower error intensity and reduced spatial extent of dominant residual regions, consistent with the aggregate test metrics in Table~\ref{tab:original_protocol_complete}. These cross-sectional visualizations complement the full-3D quantitative metrics by illustrating the spatial distribution of residuals under a fixed, method-independent rendering protocol.

\subsection{Fixed Training-Set Target Statistics}
The main experiments use one set of training-field means and standard deviations. As in the main text, $y_p$ denotes kinematic pressure and $y_u,y_v,y_w$ denote the velocity components. In this channel order, the fitted constants are
\begin{align*}
\boldsymbol\mu^{\mathrm{tr}}&=(0.167426,\,0.005220,\,0.018308,\,0.000938),\\
\boldsymbol\sigma^{\mathrm{tr}}&=(0.313555,\,0.166497,\,0.157807,\,0.169589).
\end{align*}
These values are rounded here for presentation; evaluation uses the full-precision constants. They are applied to every validation and test sample through Eqs.~\eqref{eq:train_target_normalization}--\eqref{eq:train_inverse_normalization}, with the joint loss in Eq.~\eqref{eq:training_loss}. Pressure is converted to Pa after reconstruction. The baseline manifest pools training cells with population variance. The 200-geometry development studies fit separate constants using their 183 training geometries. Geometry-feature transformations use the known geometry of each case, as described above.

\subsection{Capacity Comparisons}
\begin{table}[t]
\centering

\begin{tabular}{lrrr}
\toprule
Model & M & $p$ & $\mathbf u$\\
\midrule
Transolver & 0.74 & 0.11803 & 0.19628\\
Transolver++ & 0.64 & 0.14650 & 0.21630\\
LaMO & 1.96 & 0.09298 & 0.17527\\
Duet (small) & 0.73 & 0.15535 & 0.23500\\
\midrule
Transolver & 4.80 & 0.09267 & 0.17040\\
Transolver++ & 4.95 & 0.09563 & 0.18451\\
LaMO & 4.80 & 0.07844 & 0.15160\\
DoMINO & 13.90 & 0.28268 & 0.20984\\
\textbf{Duet} & 4.86 & \textbf{0.07321} & \textbf{0.13557}\\
\bottomrule
\end{tabular}
\caption{Aneumo test rL2 ($\downarrow$), averaged over 412 samples using fixed training-set target statistics. M denotes millions of parameters. DoMINO has 13.90M total parameters, of which 12.10M are active in volume prediction.}
\label{tab:capacity}
\end{table}

\paragraph{Recent and capacity-matched comparisons.}
Table~\ref{tab:capacity} adds Transolver++~\citep{luo2025transolverpp}, LaMO~\citep{tiwari2025lamo}, and DoMINO~\citep{ranade2025domino}, and expands Transolver to 4.80M parameters. At approximately 4.8M parameters, Duet reduces pressure/velocity rL2 by 21.00\%/20.44\% versus Transolver, 23.45\%/26.52\% versus Transolver++, and 6.67\%/10.57\% versus LaMO. Relative to the original 1.96M LaMO configuration, the reductions are 21.27\%/22.65\%. At the compact $\approx$0.74M parameter budget, reducing Duet's total width to 48 (12 pressure and 36 velocity channels) limits per-stream capacity, and Transolver (0.74M) achieves lower error. At the $\approx$4.8M parameter scale, Duet achieves the lowest pressure and velocity errors across all compared architectures, with pressure MAE/P99 of 13.51/48.85 Pa and velocity MAE of 0.01462 m/s.

\subsection{Cost of the Capacity-Matched Configurations}
\begin{table}[t]
\centering

\begin{tabular}{lrrr}
\toprule
Model & Time (ms) & GiB & TFLOPs\\
\midrule
Duet (4.86M) & 834.50 & 2.221 & 2.789\\
Transolver (4.80M) & 201.81 & 0.783 & 1.431\\
Transolver++ (4.95M) & 126.12 & 1.120 & 1.485\\
LaMO (4.80M) & 85.64 & 1.248 & 0.651\\
DoMINO (13.90M) & 1364.99 & 8.910 & 52.682\\
\bottomrule
\end{tabular}
\caption{Same-H800 forward cost at 139,278 cells, batch 1, FP32 inputs/weights, TF32 disabled; 10 warmups and 30 synchronized repetitions. Memory is peak allocated GiB; FLOPs are logical operations (multiply--add = 2). All test cells are predicted.}
\label{tab:cost}
\end{table}

\paragraph{Computational cost.}
Table~\ref{tab:cost} summarizes the accuracy--cost trade-off at matched capacity ($\approx$4.8M parameters). While Duet has higher forward latency and memory usage than Transolver, Transolver++, and LaMO due to its six-axis dual-stream GDN scans and SegRet's $\mathcal{O}(N^2D/L_s)$ scoring term, it remains sub-second (mean 448.71 ms across 16 native meshes; 834.50 ms at 139,278 cells) while reducing pressure and velocity errors relative to all capacity-matched baselines. Full seven-configuration scaling measurements and a paired SegRet cost breakdown are provided in the Computational Cost Protocol section below.

\subsection{Training Configurations and Additional Evaluations}

\paragraph{Main-table training configurations.}
All main Aneumo comparisons use the 794/103/103 geometry split, four conditions per geometry, seed 42, and 200 training epochs. Checkpoints minimize the sum of validation pressure and joint-velocity relative $\ell_2$ errors. Duet and its controls use AdamW, an initial learning rate of $3\times10^{-4}$, weight decay $10^{-4}$, five warmup epochs, cosine decay, and the normalized joint relative-$\ell_2$ loss. PointNet, GraphSAGE, MeshGraphNets, UPT, GNOT, Transolver, Transolver++, and LaMO use the same optimizer, learning-rate schedule, and loss. Table~\ref{tab:training_settings} lists numerical precision and effective batch sizes. Full Duet and no-exchange have 397 updates per epoch, the other Duet controls have 199, and the baselines have 265. DoMINO uses the model-specific optimizer, loss, and query sampling described below.

\begin{table*}[t]
\centering
\begin{tabular*}{\textwidth}{@{\extracolsep{\fill}}lllll@{}}
\toprule
Configurations & Precision & Global batch & Optimizer & Loss\\
\midrule
Full Duet and no-exchange & FP32 & 8 & AdamW & Joint relative $\ell_2$\\
Other Duet controls & FP32 & 16 & AdamW & Joint relative $\ell_2$\\
Eight baselines listed above & BF16 & 12 & AdamW & Joint relative $\ell_2$\\
DoMINO & BF16 & 12 & Adam & Four-field MSE\\
\bottomrule
\end{tabular*}
\caption{Training configurations for the main Aneumo comparison. All losses use fixed training-set target normalization. Global batch includes gradient accumulation.}
\label{tab:training_settings}
\end{table*}

\begin{table}[t]
\centering

\begin{tabular}{lrrrr}
\toprule
Model & Width & Depth & Slices & M params\\
\midrule
Transolver & 128 & 6 & 32 & 0.740\\
Transolver & 128 & 26 & 32 & 4.796\\
Transolver++ & 128 & 6 & 32 & 0.644\\
Transolver++ & 256 & 12 & 32 & 4.947\\
LaMO & 128 & 8 & 64 & 1.955\\
LaMO & 192 & 10 & 64 & 4.800\\
\bottomrule
\end{tabular}
\caption{Baseline model settings. Width, depth, and slice counts correspond to each architecture's native latent configuration; expanded variants are sized to match the $\approx$4.8M parameter budget.}
\label{tab:baseline_settings}
\end{table}

\paragraph{DoMINO adaptation.}
We use the volume-prediction implementation in NVIDIA PhysicsNeMo v1.1.1 with multiscale geometry/SDF encoders and local queries. Its auxiliary grid is $128\times64\times64$. The original boundary mesh and native cell query locations supply geometry; the conditioning slot carries known inlet mass flow with reference 0.004 kg/s and constant density 1050 kg/m$^3$. The model samples 8,192 native training queries per case/epoch; validation and test cover every native cell, using query chunks of 32,768. Training uses Adam, learning rate $10^{-3}$, five warmup epochs followed by cosine decay, BF16, effective batch 12, and normalized four-field MSE. This follows DoMINO's native training and query-sampling configuration. DoMINO has 13,902,429 total parameters; approximately 12.10M participate in volume prediction.

\paragraph{Structural controls.}
The no-exchange model preserves both field-specific backbones and SegRet. The no-SegRet model retains full asymmetric coupling. Direct bidirectional exchange replaces the GradProxy-transformed source by the raw pressure latent, retaining independent CrossDelta parameters and the reverse path. The shared GDN has one width-96, six-layer backbone and four output heads; an FFN width of 875 matches the full model's parameter budget to within four parameters. The one-way controls remove only one exchange direction. Whole-mesh pooling replaces every branch's SegRet by the mean of pre-GDN/CPE features, LayerNorm, a two-layer GELU MLP, and a cell-wise/channel-wise gate from the fused GDN output. MLP hidden widths 282/842 give a total budget within 204 parameters of Duet. This control retains the six coordinate scans and sample-level routing, replacing only the selective retrieval mechanism.

\begin{table*}[t]
\centering

\begin{tabular}{lrrrrrrrr}
\toprule
Configuration & Params & B/E & $p$ rL2 & $\mathbf u$ rL2 & $p$ MAE & $p$ P99 & $\mathbf u$ MAE & $\mathbf u$ RMSE\\
\midrule
Full & 4,860,800 & 8/198 & .0732096 & .1355712 & 13.51272 & 48.84697 & .0146211 & .0225916\\
No exchange & 4,790,576 & 8/198 & .0961312 & .1365176 & 16.14968 & 62.34412 & .0146257 & .0226846\\
No SegRet & 3,711,068 & 16/198 & .0859185 & .1531859 & 15.36537 & 54.46186 & .0167033 & .0253482\\
Direct exchange & 4,858,176 & 16/178 & .0845564 & .1531427 & 14.90782 & 52.61657 & .0165985 & .0252176\\
Shared GDN & 4,860,796 & 16/198 & .0810968 & .1478574 & 14.55117 & 50.18551 & .0160345 & .0244215\\
Only $p\to\mathbf u$ & 4,843,128 & 16/198 & .1117158 & .1495985 & 18.74736 & 72.70330 & .0162579 & .0247059\\
Only $\mathbf u\to p$ & 4,808,248 & 16/198 & .0847238 & .1536090 & 15.34118 & 53.69560 & .0166026 & .0251466\\
Small Duet & 734,960 & 16/188 & .1553506 & .2350012 & 24.33209 & 93.25992 & .0259525 & .0375004\\
Whole-mesh pooling & 4,860,596 & 16/178 & .0836150 & .1561571 & 14.91868 & 54.21474 & .0168785 & .0256917\\
\bottomrule
\end{tabular}
\caption{Full-precision source values for the nine formal Duet configurations (412 test samples). Pressure errors are in Pa; velocity MAE/RMSE are in m/s. B is global batch size and E is the validation-selected epoch. All runs have a 200-epoch training budget.}
\label{tab:full_controls}
\end{table*}

\paragraph{Interpretation of the controls.}
Full Duet improves both fields over every structural control, including both one-way variants, direct exchange, and the parameter-matched shared GDN. Notably, enabling only one exchange direction yields higher velocity error than removing exchange altogether, and ordinary bidirectional exchange underperforms the shared GDN---indicating that the components act synergistically: field-specific streams, the learned pressure-latent difference proxy, and bidirectional feedback are jointly needed to realize the full accuracy gain under the reported training budgets.

\paragraph{Small-capacity comparison.}
The compact six-layer Duet uses total width 48 (12 pressure and 36 velocity channels; 734,960 parameters). At this narrower per-stream width, its pressure and velocity errors are 31.62\% and 19.73\% higher than the 0.74M Transolver, indicating that dual-stream separation requires sufficient per-stream channel capacity to realize its advantage. The three-layer, width-64 model evaluated in the development learning-rate study below is a distinct 739,958-parameter configuration.

\subsection{Development Learning-Rate Study}
This study uses 183 training and 17 validation geometries (732/68 samples), fitting target constants only to its training partition. For Duet and Transolver at approximately 0.74M and 4.8M, we run initial learning rates $\{10^{-4},3\times10^{-4},10^{-3}\}$ for 30 epochs each. All 12 runs use BF16, batch 1, AdamW, five warmup epochs and a 30-epoch cosine schedule. Checkpoints and learning rates are selected purely by summed validation pressure and joint-velocity rL2 on this development split, independently of the held-out test set and main-table configurations.

\begin{table}[t]
\centering

\begin{tabular}{lrrr}
\toprule
Model / M params & LR & $p$ rL2 & $\mathbf u$ rL2\\
\midrule
Duet / 0.740 & $10^{-4}$ & .15900 & .29910\\
 & $3\times10^{-4}$ & .11687 & .22337\\
 & $10^{-3}$ & .09091 & .18099\\
Transolver / 0.740 & $10^{-4}$ & .15876 & .29943\\
 & $3\times10^{-4}$ & .15023 & .26350\\
 & $10^{-3}$ & .15561 & .24904\\
Duet / 4.861 & $10^{-4}$ & .11112 & .21714\\
 & $3\times10^{-4}$ & .07787 & .16998\\
 & $10^{-3}$ & .06422 & .13585\\
Transolver / 4.796 & $10^{-4}$ & .19865 & .36365\\
 & $3\times10^{-4}$ & .15127 & .28619\\
 & $10^{-3}$ & .13656 & .25483\\
\bottomrule
\end{tabular}
\caption{Thirty-epoch development validation results. All selected checkpoints occur at epoch 30; each model/budget selects $10^{-3}$ within this short budget.}
\label{tab:lr_study}
\end{table}

\paragraph{Further development controls.}
Under the same development split and its training-only normalization, three runs complete 200 epochs with BF16, effective batch 4, initial learning rate $3\times10^{-4}$, five warmup epochs, AdamW and cosine decay. The width-64/three-layer Duet gives validation errors 0.08521697/0.17035389 (selected epoch 180); full Duet gives 0.05681437/0.12085583 (epoch 186). Uniform aggregation of the existing segment summaries---removing query/key scoring and top-$k$ selection while adjusting FFN width to match capacity (4,863,104 parameters)---yields validation errors of 0.05587392/0.11965933 (epoch 174), slightly outperforming full Duet on this smaller 200-geometry development split. Unlike the whole-mesh global pooling control evaluated on the full 1{,}000-geometry test benchmark (where full Duet outperforms global pooling by 14.21\%/15.18\%), this variant preserves multi-axis segment summaries and is evaluated only under the smaller development split.

\subsection{Computational Cost Protocol}
The cross-model measurements use one NVIDIA H800, batch 1, FP32 inputs and weights, autocast and PyTorch TF32 disabled, 10 warmups and 30 CUDA-synchronized repetitions on each of 16 native meshes (29,508--139,278 cells). Inputs reside on the GPU before timing. Timing covers the complete model forward pass but excludes disk I/O, geometry preprocessing, coordinate sorting, graph/SDF construction, host-to-device transfer, and error evaluation. DoMINO recomputes its geometry encoding on every forward pass and queries all cells in 32,768-point chunks. GraphSAGE uses its preconstructed radius graph.

\begin{table*}[t]
\centering

\begin{tabular}{lrrrrrrr}
\toprule
Model & M & Mean ms & 139k ms & Max GiB & Samples/s & Mean TFLOPs & 139k TFLOPs\\
\midrule
Duet & 4.86 & 448.71 & 834.50 & 2.221 & 2.23 & 1.242 & 2.789\\
Transolver & 4.80 & 104.69 & 201.81 & .783 & 9.55 & .714 & 1.431\\
Transolver++ & 4.95 & 65.06 & 126.12 & 1.120 & 15.37 & .741 & 1.485\\
LaMO & 4.80 & 44.36 & 85.64 & 1.248 & 22.54 & .325 & .651\\
DoMINO & 13.90 & 763.86 & 1364.99 & 8.910 & 1.31 & 26.307 & 52.682\\
Transolver & .74 & 23.25 & 44.38 & .569 & 43.01 & .113 & .227\\
GraphSAGE & .37 & 27.15 & 54.28 & 2.426 & 36.83 & .054 & .108\\
\bottomrule
\end{tabular}
\caption{Seven configurations on the same H800: means over 16 meshes, cost at 139,278 cells, and maximum peak allocated memory. Throughput is total predictions divided by total elapsed forward time. M denotes parameter count in millions.}
\label{tab:cost_full}
\end{table*}

Per-mesh latency is the mean of 30 repetitions, followed by equal averaging over meshes; no timing outliers are discarded. Peak memory is PyTorch allocated memory, not reserved memory or total device usage. Logical forward FLOPs count a multiply--add as two operations and include dense projections, convolutions, attention, normalization, activation, reductions, and the actual chunked GDN/WY/state-transfer algorithm rather than a sequential recurrence approximation. LaMO's SSD and DoMINO's floating-point query distances are included. Data movement, integer indexing/comparisons, random-number generation, hardware padding and redundant parallel-reduction work are excluded. All values reflect logical floating-point operations.

Because forward latency and memory depend solely on network architecture rather than learned weight values, Duet (4,860,800 parameters) and GraphSAGE load their sample-wise-protocol checkpoints of the identical architecture for timing, while all other baselines load their fixed-statistics checkpoints. All reported forward passes cover the complete mesh and produce finite outputs.

\paragraph{Paired SegRet cost.}
A separate H200 experiment compares full Duet to no-SegRet on the same 16 meshes with FP32, batch 1, TF32 disabled, 10 warmups and 30 synchronized repetitions. The mean latency is 420.37/330.74 ms; at 139,278 cells it is 783.31/571.81 ms with peak allocated memory 2.259/1.308 GiB. Thus SegRet increases mean latency by 27.1\%. Because these paired measurements were collected on an H200, they are reported separately from the H800 cross-model table.

\subsection{Aircraft CFD Evaluation}
\begin{figure*}[t]
\centering
\includegraphics[width=0.92\textwidth]{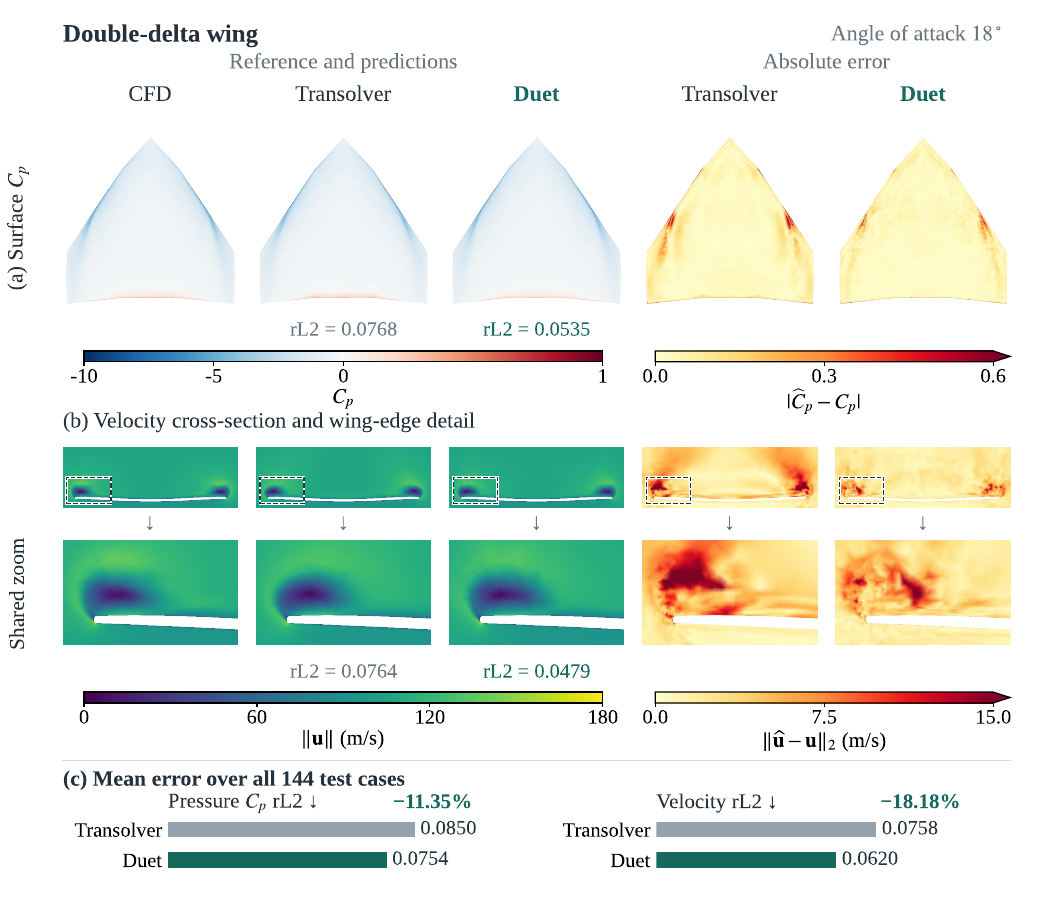}
\caption{Qualitative and aggregate comparison on the Double-Delta aircraft benchmark (Duet 4.86M vs.\ Transolver 1.13M). The displayed test case (angle of attack $18^\circ$) is selected as the case closest to Duet's median $(C_p, \mathbf{u})$ relative $\ell_2$ errors over all 144 test cases, independently of baseline errors. \textbf{(a)} Upper-surface pressure coefficient $C_p$ and absolute error $|\hat{C}_p - C_p|$ under shared color scales (diverging $C_p$ scale centered at $0$). \textbf{(b)} Speed $\|\mathbf{u}\|$ and vector-velocity error $\|\hat{\mathbf{u}} - \mathbf{u}\|_2$ on a transverse plane at $x/L=2.728$, together with a shared zoom of the wing-edge vortex region. Annotated single-case relative $\ell_2$ errors in (a)--(b) are evaluated over all 2{,}655{,}684 native 3D mesh nodes of this case; error colorbars are capped at the pooled 99.5th percentile with triangular extensions indicating saturation. \textbf{(c)} Mean relative $\ell_2$ errors over all 144 test cases.}
\label{fig:aircraft_double_delta}
\end{figure*}

Duet and Transolver are trained separately on Double-Delta aircraft CFD using that dataset's split and fixed training-set target statistics. The split contains 208 training and 32 development geometries, each with nine angles of attack (1,872/288 cases), and 16 unseen test geometries with nine angles each (144 cases). The reported seed-42 models train for 100 epochs with global batch 4, AdamW at $3\times10^{-4}$, weight decay $10^{-4}$, three warmup epochs and cosine decay. Each training context contains 65,536 sampled native nodes. The loss sums normalized $C_p$ and joint-velocity relative errors with equal weights. The reported test evaluation uses the common final epoch-100 checkpoint, partitions all native test nodes into deterministic random global contexts, and scores every node once, excluding padding. The aircraft benchmark uses a 65,536-node context sampling protocol during training and full-mesh evaluation at test time, comparing Duet (4.86M parameters) with a 1.13M-parameter Transolver baseline trained from scratch on the same domain. Test $C_p$ and joint-velocity relative $\ell_2$ errors are 0.07536558 and 0.06203052 for Duet versus 0.08501805 and 0.07580936 for Transolver, corresponding to relative reductions of 11.35\% and 18.18\% against the CFD reference fields. Across the 144 test cases, Duet outperforms Transolver on 127 cases for $C_p$, 136 cases for velocity, and 125 cases on both fields. Figure~\ref{fig:aircraft_double_delta} shows a median-case qualitative comparison alongside the 144-case mean errors.

\subsection{Qualitative Comparisons with Fixed Training Statistics}
\label{sec:fixed_stats_qualitative}
The following examples show predictions under fixed training-set normalization at inlet mass flows of $m=0.001$, $0.002$, and $0.004$ kg/s, using the model configurations in the main comparison.

The columns are GT, PointNet, GraphSAGE, MeshGraphNets, UPT, GNOT, Transolver, Transolver++, LaMO, DoMINO, and Duet; Transolver, Transolver++, and LaMO use their original 0.74M, 0.64M, and 1.96M configurations, respectively, matching the main table. Each row uses shared color limits across all methods, matching the per-geometry scales used in Figs.~\ref{fig:original_qualitative}--\ref{fig:supp_geometry_c}; values outside the display range saturate to the endpoint colors (indicated by triangular colorbar extensions). Native-cell predictions are interpolated onto the mesh nodes and sampled on the same geometry-centered plane. Pressure is converted from kinematic pressure to Pa using $\rho=1050~\mathrm{kg/m^3}$, and speed is shown in m/s. The fourth row displays pointwise speed-magnitude error $|\|\hat{\mathbf u}\|-\|\mathbf u\||$ (complementing the directional joint-vector rL2 metric in Table~\ref{tab:main}).

All predictions use the checkpoints evaluated in Table~\ref{tab:main}.

\begin{figure*}[t]
\centering
\includegraphics[width=\textwidth]{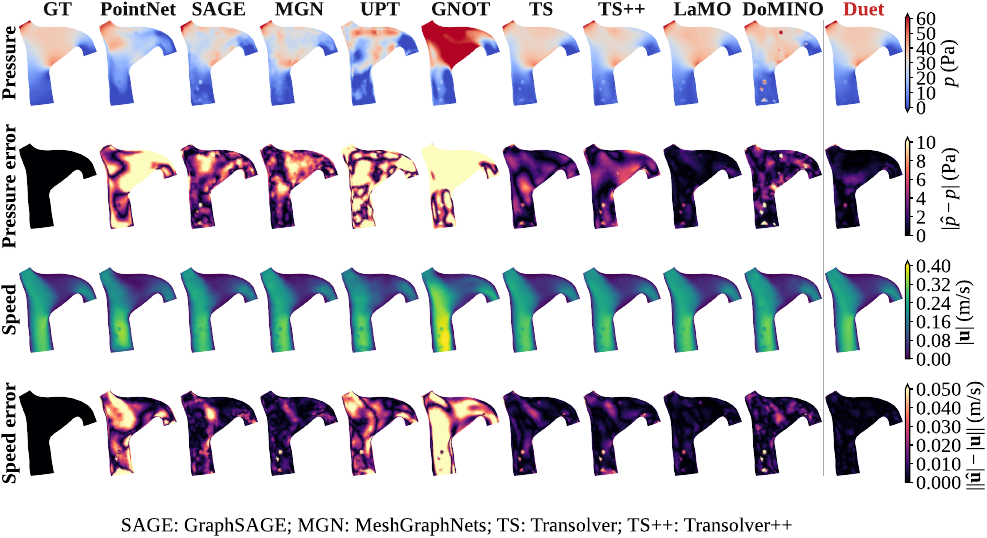}
\caption{Low-flow comparison at $m=0.001$ kg/s under fixed training-set normalization. All methods share the same slice and within-row color scales.}
\label{fig:fixed_supp_geometry_a}
\end{figure*}

\begin{figure*}[t]
\centering
\includegraphics[width=\textwidth]{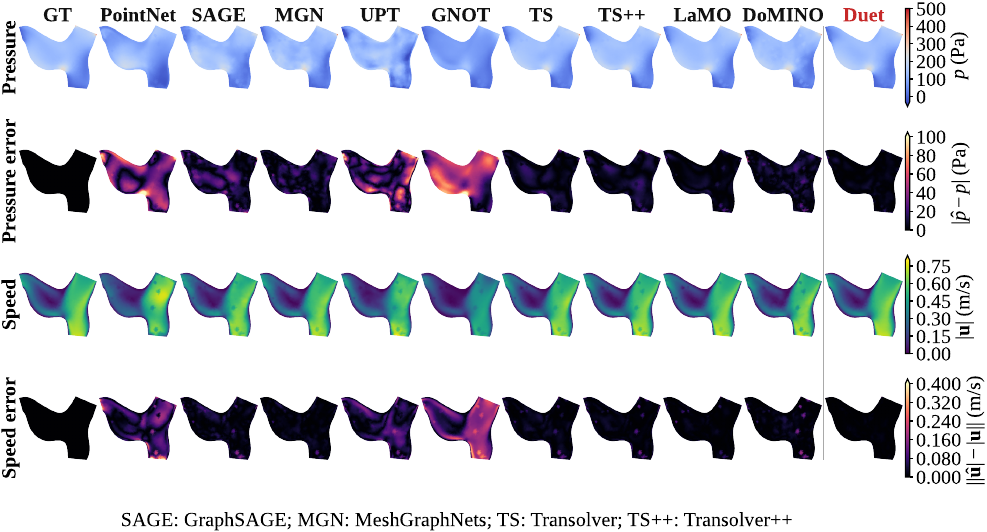}
\caption{Intermediate-flow comparison at $m=0.002$ kg/s under fixed training-set normalization. Layout and rendering follow Fig.~\ref{fig:fixed_supp_geometry_a}.}
\label{fig:fixed_supp_geometry_b}
\end{figure*}

\begin{figure*}[t]
\centering
\includegraphics[width=\textwidth]{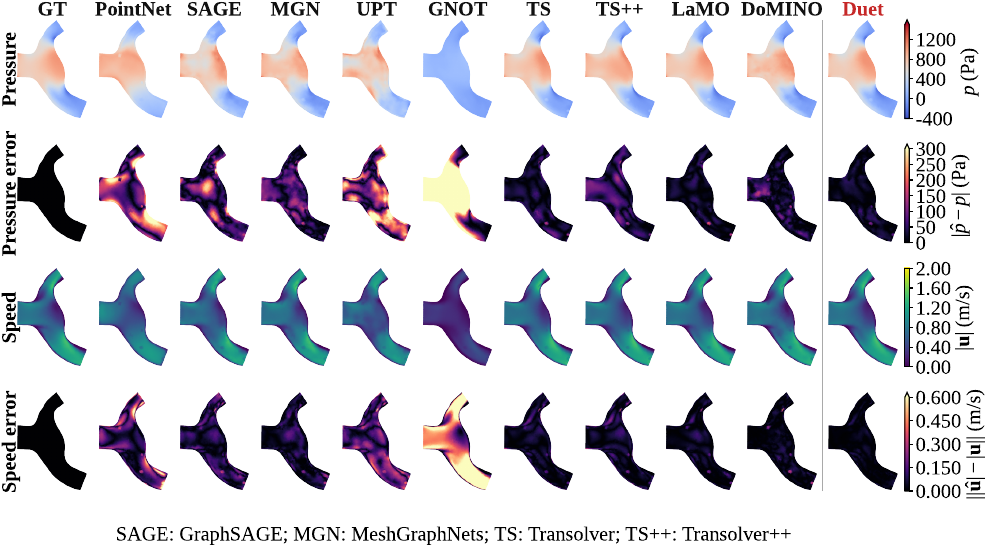}
\caption{High-flow comparison at $m=0.004$ kg/s under fixed training-set normalization. This case has a larger physical-field range; its scales are shared across methods within each row.}
\label{fig:fixed_supp_geometry_c}
\end{figure*}

\subsection{Multi-Axis Segment Retrieval Algorithm}
In Algorithm~\ref{alg:segret}, $\mathrm{MeanValid}$ averages the valid cells in each segment, excluding padding in the final segment. Segments follow consecutive positions in a coordinate ordering; their cells may occupy different parts of the native mesh graph. Each cell retrieves from the complete segment pool, including its own segment. This gives access to both nearby and distant segment summaries.
\begin{algorithm}[t]
\caption{Multi-axis segment retrieval (SegRet)}
\label{alg:segret}
\textbf{Input}: Pre-GDN features $\mathbf{H}^{\mathrm{in}}$, post-GDN features $\mathbf{H}^{\mathrm{out}}$, and axis orderings $\Pi=\{\pi_x,\pi_y,\pi_z\}$\\
\textbf{Parameter}: Segment length $L_s$ and retrieval depth $K_{\rm ret}$\\
\textbf{Output}: $\mathbf{H}^{\mathrm{seg}}$
\begin{algorithmic}[1]
\STATE $S \leftarrow \lceil N/L_s\rceil$
\FOR{$r\in\{x^+,y^+,z^+\}$}
  \STATE $\mathbf{H}^{\mathrm{in},r}\leftarrow\pi_r(\mathbf{H}^{\mathrm{in}})$; $\mathbf{H}^{\mathrm{out},r}\leftarrow\pi_r(\mathbf{H}^{\mathrm{out}})$
  \STATE Partition $\mathbf{H}^{\mathrm{in},r}$ into $S$ segments of length $L_s$
  \FOR{$j=1,\ldots,S$}
    \STATE $\mathbf{s}_j^r\leftarrow W_s^r\mathrm{LN}(\mathrm{MeanValid}(\mathrm{seg}_j^r))$
  \ENDFOR
  \STATE $k_{\mathrm{eff}}\leftarrow\min(K_{\rm ret},S)$
  \STATE $\mathbf{Q}^r\leftarrow W_q^r\mathbf{H}^{\mathrm{out},r}$; $\mathbf{K}^r\leftarrow[W_k^r\mathbf{s}_j^r]_j$; $\mathbf{V}^r\leftarrow[W_v^r\mathbf{s}_j^r]_j$
  \FOR{$i=1,\ldots,N$}
    \STATE $\mathcal{J}_i^r\leftarrow\mathrm{TopK}(\mathbf{q}_i^r(\mathbf{K}^r)^\top,k_{\mathrm{eff}})$
    \STATE $\mathbf{a}_i^r\leftarrow\mathrm{softmax}(\mathbf{q}_i^r(\mathbf{K}_{\mathcal{J}_i^r}^r)^\top/\sqrt{D})$
    \STATE $\mathbf{c}_i^r\leftarrow\mathbf{a}_i^r\mathbf{V}_{\mathcal{J}_i^r}^r$
    \STATE $\mathbf{g}_i^r\leftarrow\sigma(W_g^r\mathbf{h}_i^{\mathrm{out},r})$
    \STATE $\mathbf{h}_i^{\mathrm{ret},r}\leftarrow\mathbf{h}_i^{\mathrm{out},r}+\mathbf{g}_i^r\odot W_o^{\mathrm{ret},r}\mathbf{c}_i^r$
  \ENDFOR
  \STATE $\mathbf{H}^{\mathrm{ret}}_r\leftarrow\pi_r^{-1}(\mathbf{H}^{\mathrm{ret},r})$
\ENDFOR
\STATE $\boldsymbol{\omega}\leftarrow\mathrm{softmax}(\mathrm{MLP}(\mathrm{Mean}(\mathbf{H}^{\mathrm{out}})))$
\STATE $\mathbf{H}^{\mathrm{seg}}\leftarrow\sum_{r\in\{x^+,y^+,z^+\}}\omega_r\mathbf{H}^{\mathrm{ret}}_r$
\STATE \textbf{return} $\mathbf{H}^{\mathrm{seg}}$
\end{algorithmic}
\end{algorithm}

\subsection{Additional Implementation Details}
Coordinates are centered and per-axis $z$-scored per case.  Cell volumes are log-transformed, and wall distances transformed as
$d^\prime=d^{-0.6}$; both are per-case $z$-scored.  For adjacency count
$r_i$, the degree feature is standardized within each geometry as
$\delta_i=[\log(r_i+0.5)-\mu_{\log(r+0.5)}]/
[\sigma_{\log(r+0.5)}+\varepsilon]$.  The boundary condition $m$ is linearly
mapped from its physical range to $[0,1]$ and broadcast to all cells. These per-case transformations express geometry at a relative scale. Axis-based scans depend on the orientation of the coordinate frame.

\paragraph{Sample-level multi-view aggregation.}
An unstructured mesh admits no canonical ordering. We maintain $C$ candidate orderings; in the default model these are the six coordinate-axis orderings $\mathcal{R}=\{x^+, x^-, y^+, y^-, z^+, z^-\}$ ($C{=}6$), each with a dedicated GDN layer. Let $\mathbf{H}_{\mathrm{res}}$ denote the block input and $\mathbf{X}=\mathrm{LN}(\mathbf{H}_{\mathrm{res}})$. A small sample-level router produces softmax weights over all $C$ views before CPE:
\begin{equation}
  \bar{\mathbf{X}} = \tfrac{1}{N}\sum_i \mathbf{X}_i,
  \qquad
  \mathbf{a} = \mathrm{softmax}\!\left(
    \mathrm{MLP}(\bar{\mathbf{X}})
  \right) \in \Delta^{C-1},
  \label{supp_detail:eq:router}
\end{equation}
After applying the CPE defined below, the GDN outputs are fused as:
\begin{equation}
  \mathbf{H}^{\mathrm{global}} = \sum_{r=1}^{C}
    a_r\, \mathcal{S}_{\pi_r}(\widetilde{\mathbf{X}}).
  \label{supp_detail:eq:view_agg}
\end{equation}
The routing weights $\mathbf{a}$ are shared across all tokens of a given geometry sample, so the router only redistributes weight among the six coordinate scans rather than enforcing sparsity; per block we run $C{=}6$ GDN passes regardless of mesh size.

\paragraph{Convolutional positional encoding (CPE).}
Before the GDN passes, a short-range CPE is applied to $\mathbf{X}$ using the
first available ordering $\pi_0$:
\begin{equation}
  \widetilde{\mathbf{X}} = \mathbf{X}
    + \pi_0^{-1}\!\left(
        \mathrm{DWConv}_{k=3}\!\left(\pi_0(\mathbf{X})\right)
      \right),
  \label{supp_detail:eq:cpe}
\end{equation}
where $\mathrm{DWConv}_{k=3}$ denotes a depthwise 1-D convolution with
kernel size 3.  A separate local depthwise convolution (kernel size $k_{\rm
local}$, SiLU activation) further enhances local geometric context.

We use
\texttt{flash-linear-attention} v0.4.2 with $\ell_2$-normalized Q/K,
size-4 short convolutions on Q/K/V, and a gated normalized output projection.

\subsection{Pressure-Gradient Motivation}
Equation~\eqref{eq:ns_motivation} in the main text gives the governing momentum and continuity equations that motivate directional exchange. Learnable differential operators have also been used in PDE-Net~\citep{long2018pdenet} for governing-equation discovery on regular grids. Duet uses a latent difference filter for cross-stream coupling. Its depthwise stencil acts along the fixed $x^+$ ordering without physical-spacing weights, serving as a learnable latent difference proxy rather than a discrete 3D physical gradient operator. The reverse path uses velocity-latent content to update pressure features; training supervises the predicted fields directly.

\end{document}